\documentclass[letterpaper]{article} 
\usepackage{aaai2027}  
\usepackage[hyphens]{url}  
\usepackage{graphicx} 
\usepackage{natbib}  
\usepackage{caption} 
\usepackage{algorithm}
\usepackage{algorithmic}

\usepackage{amsmath}
\usepackage{amssymb}
\usepackage{amsfonts}
\usepackage{mathtools}
\usepackage{amsthm}
\usepackage{bm}
\usepackage{booktabs}
\usepackage{array}
\usepackage{multirow}
\usepackage{xcolor}
\usepackage[most]{tcolorbox}
\tcbuselibrary{skins,breakable}
\usepackage{subcaption}
\usepackage{pifont}
\usepackage{longtable}
\usepackage{csquotes}

\newcommand{\hlnew}[1]{#1}
\newcommand{\hlnewtext}[1]{#1}
\newcommand{\hlred}[1]{#1}
\newcommand{\hlsix}[1]{#1} 
\newenvironment{hlblock}{}{}

\theoremstyle{plain}
\newtheorem{theorem}{Theorem}

\theoremstyle{definition}
\newtheorem{definition}[theorem]{Definition}

\theoremstyle{remark}
\newtheorem{remark}[theorem]{Remark}

\title{SROT: Semi-Relaxed Optimal Transport for Targeted Instruction Data Selection}

\author{
    Chengshuo Du\textsuperscript{\rm 1}\textcolor{black}{\equalcontrib},
    Meizhi Yu\textsuperscript{\rm 2}\textcolor{black}{\equalcontrib},
    Wenxuan Zhong\textsuperscript{\rm 2},
    Ping Ma\textsuperscript{\rm 2}\textcolor{black}{\corresponding},
    Cheng Meng\textsuperscript{\rm 1}\textcolor{black}{\corresponding}
}
\affiliations{
    \textsuperscript{\rm 1}Center for Applied Statistics, Institute of Statistics and Big Data, Renmin University of China, Beijing 100872, China\\
    \textsuperscript{\rm 2}Department of Statistics, University of Georgia, Athens, GA 30602, USA\\
    \textcolor{black}{\{duchengshuo,chengmeng\}@ruc.edu.cn, \{my49788,wenxuan,pingma\}@uga.edu}
}

\begin{document}

\maketitle
\begin{abstract}
Instruction tuning is essential for adapting Large Language Models (LLMs), yet large heterogeneous instruction pools often contain irrelevant and redundant samples for a given target task. Existing influence-based selection methods score each source example independently, which can over-select redundant high-similarity samples, while recent optimal transport (OT) approaches use distribution matching but still construct subsets through greedy selection and nearest-neighbor approximations. In this paper, we propose \textbf{Semi-Relaxed Optimal Transport (SROT)} for targeted instruction data selection. SROT is an asymmetric OT formulation that enforces full coverage of the target distribution while relaxing the source marginal through an upper-bound constraint. The resulting coupling induces source selection weights through global competition among samples, providing an interaction-aware alternative to additive scoring and local greedy construction. We instantiate an efficient Bregman proximal solver and provide theoretical guarantees covering algorithmic convergence, a regret bound for Top-$k$ rounding, and the effect of SROT matching on target-gradient descent. Experiments show that SROT selects subsets with substantially lower redundancy and higher coverage than strong baselines while achieving improved downstream performance across diverse tasks and backbones.
\end{abstract}

\section{Introduction}
Large Language Models (LLMs) \citep{radford2019language,brown2020language} have become a cornerstone of modern AI, enabling broad applications from natural language processing to visual representation learning and beyond \citep{touvron2023llama,he2022masked,radford2021learning,fang2026knowledge}.
A common way to adapt LLMs to downstream tasks is \emph{instruction tuning} \citep{wei2021finetuned,chung2024scaling}, namely supervised fine-tuning on instruction-response pairs that elicit desired task behavior. Despite its effectiveness, instruction tuning often relies on massive and heterogeneous data pools, where the quality and relevance of individual examples can vary substantially across target tasks \citep{ouyang2022training}. As a result, training on the entire pool is not only computationally expensive, but may also hurt target-task performance when irrelevant, redundant, or low-quality samples dominate the optimization process \citep{chung2024scaling}.
This motivates \emph{targeted instruction data selection}: given a small target set, we select a subset from a large instruction-tuning pool to maximize downstream performance on the target task \citep{xia2024less}. 
Recent studies show that fine-tuning on as little as 5\% of the pool can match or even outperform training on the full pool, substantially reducing computational cost while improving target performance \citep{xia2024less,feng2025tarot}.

\textcolor{black}{Most existing approaches to targeted instruction data selection assign each sample an importance score, often using influence functions \citep{koh2017understanding}, and construct a subset through Top-$k$ selection \citep{xia2024less}. Although effective in some settings, this pipeline treats data utility as approximately additive, scoring samples independently without explicitly modeling their interactions. It can therefore overlook redundancy, where selected samples provide similar information, and complementarity, where samples become valuable when selected together. This limitation is especially pronounced for multimodal target distributions, where selection requires covering distinct target regions rather than repeatedly matching locally similar samples \citep{feng2025tarot}.}

\begin{figure}[t]
    \centering
    \includegraphics[width=0.9\linewidth]{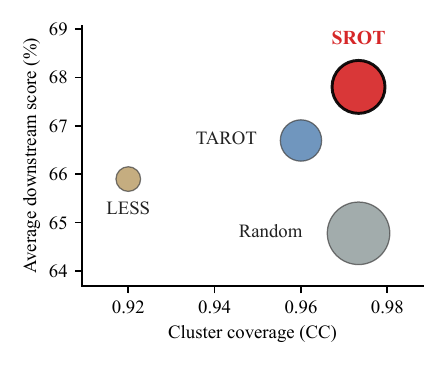}
    \caption{Accuracy vs.\ diversity (cluster coverage) for Llama-3-8B, averaged over BBH/MMLU/TyDiQA. Bubble size reflects lower redundancy (lower APS). SROT is Pareto-optimal, attaining the highest accuracy at top-tier diversity.}
    \label{fig:teaser}
\end{figure}

\textcolor{black}{A recent alternative views targeted data selection as a distribution-matching problem. TAROT \citep{feng2025tarot} uses optimal transport (OT) \citep{peyre2019computational} to select source samples whose distribution matches the target set. An exact greedy procedure would repeatedly select the sample yielding the largest decrease in OT distance, but evaluating these marginal gains requires repeated OT solves and is computationally expensive at instruction-tuning scale. TAROT therefore adopts nearest-neighbor candidate retrieval and potential-based scoring. Although these approximations improve efficiency, they may weaken the global coupling of OT and favor local matching rather than ensure global target coverage, especially for multimodal targets.}

These limitations motivate our key question:
\emph{Can targeted instruction data selection be formulated as a globally coupled OT optimization that directly induces a diverse, target-covering subset without extra greedy or nearest-neighbor approximations?}

\textbf{Our key idea.}
We answer this question by internalizing subset selection into the transport formulation itself: we optimize a coupled transport plan whose target marginal is fixed while the source marginal is allowed to adapt. Fixing the target marginal enforces full coverage of the target set, while relaxing the source marginal allows the method to concentrate mass on a small subset of useful source samples. To prevent the source mass from collapsing onto only a few points, we impose an upper-bound constraint on each source marginal. This constraint creates competition among similar source samples: once one source point explains part of the target mass, redundant neighboring points cannot all receive arbitrarily large mass. The resulting formulation, which we call SROT, produces a soft selection vector directly from the transport plan and jointly accounts for target relevance, target coverage, and source-side redundancy.

Our contributions are summarized as follows:
\begin{enumerate}
    \item We introduce SROT, a new OT-based method for targeted instruction data selection with asymmetric marginal constraints: the target marginal is fixed to enforce full coverage, while relaxing the source marginal permits concentration and its upper bound prevents collapse onto too few source samples.
    \item We instantiate SROT as a practical globally coupled selector for targeted instruction data selection. The method directly obtains source weights from the transport plan and then rounds them to a training subset.
    \item We provide theoretical analysis for SROT, including convergence guarantees for the entropic SROT solver, convergence of the Bregman proximal refinement toward the unregularized SROT optimum, a regret bound for Top-$k$ rounding, and a one-step target-risk bound in gradient space.
    \item Through extensive experiments and diversity analyses, we show that SROT improves subset quality: it selects lower-redundancy and higher-coverage subsets than strong influence-based baselines and existing OT-based selectors, leading to stronger downstream performance.
\end{enumerate}

\begin{figure*}[t]
    \centering
    \includegraphics[width=0.9\textwidth]{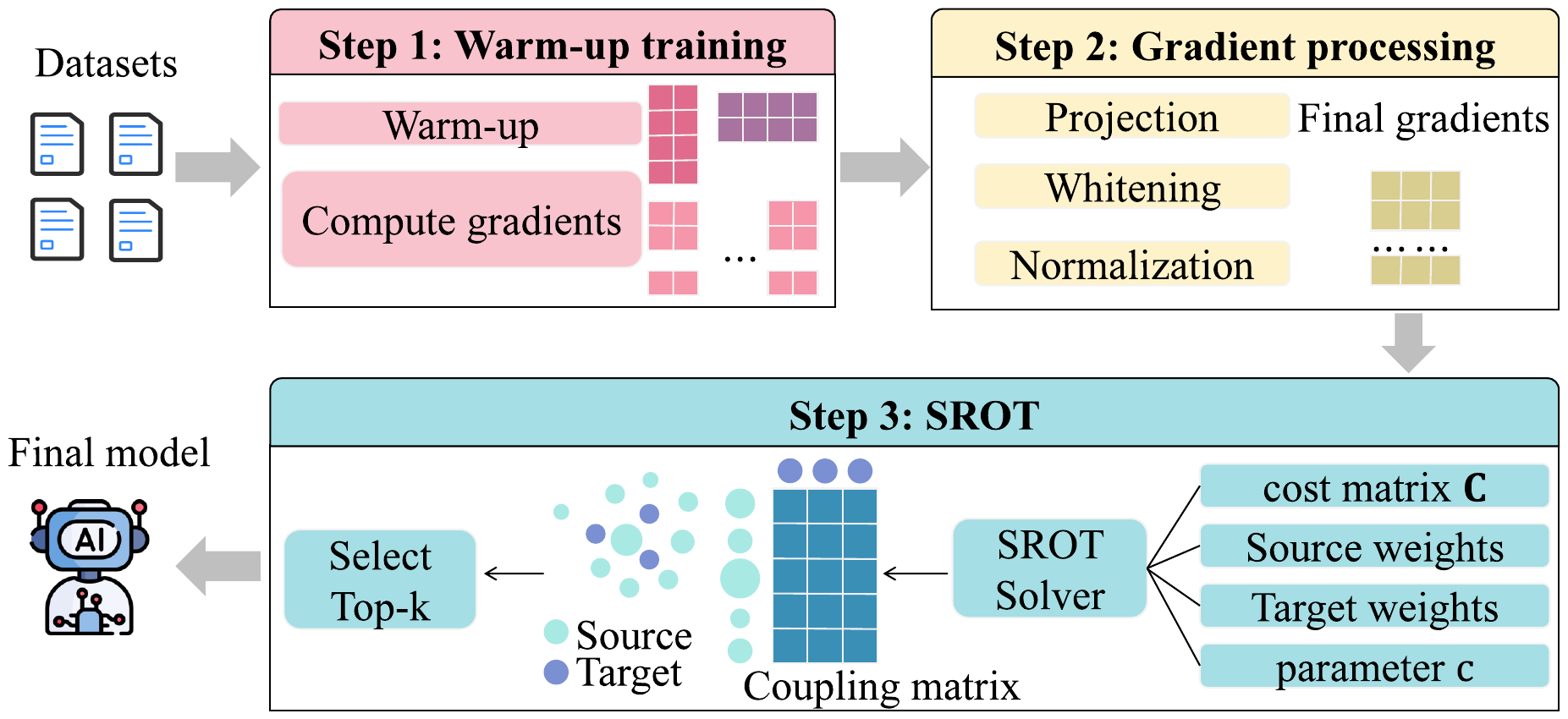}
    \caption{Framework of SROT. We warm up the model to extract gradient embeddings and then solve an SROT coupling to obtain source selection weights for targeted instruction data selection.}
    \label{fig:framework}
\end{figure*}

\section{Problem Setup and Related Work}
\label{sec:prelim}

\subsection{Problem Setup}
\label{sec:setup}
We address the problem of targeted instruction data selection.
Let $\mathcal{D}_s=\{z_i\}_{i=1}^n$ denote a large source pool of instruction--response pairs, and $\mathcal{D}_t=\{\tilde{z}_j\}_{j=1}^m$ denote a small target set representing the desired downstream task, with $m \ll n$. $\mathcal{D}_t$ is a validation set used only for selection; the held-out test split is used only for final evaluation.
Given a budget $k$, the goal is to select a subset $S \subseteq [n]$ with $|S|=k$ such that fine-tuning on $S$ maximizes performance on the target task.

We frame this objective essentially as a distribution matching problem.
We represent the source and target datasets as discrete probability distributions $\mu \in \Delta_n$ and $\nu \in \Delta_m$, respectively, where $\Delta_d := \{p\in \mathbb{R}_+^d : \mathbf{1}^\top p = 1\}$.
Furthermore, we assume a cost matrix $\mathbf{C} \in \mathbb{R}^{n \times m}$, where each entry $C_{ij}$ quantifies the discrepancy between source sample $z_i$ and target sample $\tilde{z}_j$.

\subsection{Related Work}

We focus on two families of targeted instruction data selection methods that are most closely related to SROT: (1) influence-based methods, which estimate the utility of each sample based on gradient alignment; and (2) distribution-matching methods, particularly those based on Optimal Transport (OT), which minimize the discrepancy between the selected subset and the target data.

Influence-based methods assign each source sample a scalar score estimating its contribution to target performance.
Due to the prohibitive cost of Hessian-based influence functions for LLMs, recent work adopts first-order approximations based on gradient inner products \citep{pruthi2020estimating,xia2024less}.
Consider a source sample $z_i \in \mathcal{D}_s$ and a target sample $\tilde{z}_j \in \mathcal{D}_t$.
The influence is approximated by:
\begin{equation*}
    \mathrm{Inf}_t(z_i, \tilde{z}_j) 
    = -\eta_t \left\langle \nabla_\theta \ell(\theta_t; z_i), 
    \nabla_\theta \ell(\theta_t; \tilde{z}_j) \right\rangle .
\end{equation*}
Scores are then aggregated over checkpoints and target samples to obtain sample importance scores:
\begin{equation*}
    s_i := \sum_{\tilde{z}_j \in \mathcal{D}_t}\sum_{r=1}^{R}
    -\eta_r
    \left\langle \nabla_\theta\ell(\theta_r;z_i),
    \nabla_\theta\ell(\theta_r;\tilde z_j)\right\rangle .
\end{equation*}
A limitation of this pipeline is its independent scoring mechanism:
each sample is evaluated separately, and Top-$k$ selection maximizes the additive objective
\begin{equation*}
    U(S)=\sum_{z_i\in S}s_i .
\end{equation*}
Such additive scoring ignores interactions among selected samples and may lead to redundant selections.
LESS mitigates this issue through label-conditioned selection, whereas our approach captures global interactions through coupled transport optimization without requiring subtask labels.

Another line of work formulates targeted instruction data selection as a distribution matching problem.
Optimal Transport (OT) provides a principled framework for measuring discrepancies between source and target distributions \citep{peyre2019computational}.
Given source weights $\mu$, target weights $\nu$, and cost matrix $\mathbf C$, OT computes the balanced OT cost through a transport coupling $\mathbf P$:
\begin{equation}
\mathcal{W}(\mu,\nu)
:=\min_{\mathbf P\ge0}\langle \mathbf C,\mathbf P\rangle,
\quad
\text{s.t. }
\mathbf P\mathbf1_m=\mu,
\mathbf P^\top\mathbf1_n=\nu .
\end{equation}
\textcolor{black}{OT has been studied for sampling and scalable computation~\citep{zhang2023representative,meng2019projection,li2023importance,ouyang2026sparsification,ouyang2027sparse}. Its applications also include representation compression, invariant distribution comparison, and LLM decoding~\citep{wang2025gaussian,lin2026seint,du2027scot}.}
TAROT~\citep{feng2025tarot} selects subsets by minimizing the Wasserstein distance between the selected subset and the target distribution through greedy OT optimization.
However, exact greedy selection requires repeatedly solving OT problems and is computationally expensive.
TAROT therefore adopts nearest-neighbor candidate retrieval and potential-based approximations, which may weaken the global coupling of OT.
In contrast, we directly formulate subset selection as a semi-relaxed OT problem, enabling globally coupled selection without iterative greedy search.

\section{Method}
\label{sec:method}
Figure~\ref{fig:framework} summarizes our framework, which consists of three main steps.
\textbf{Step~1 (Warm-up training).}
We first perform warm-up training on a subset of the source pool. To capture training dynamics, we extract per-sample gradients across multiple checkpoints and aggregate them into a trajectory representation $\mathbf{g}(z)$ for each source sample $z_i\in\mathcal{D}_s$ and target sample $\tilde z_j \in\mathcal{D}_t$.
\textbf{Step~2 (Shared gradient feature processing).}
Following LESS~\citep{xia2024less}, we randomly project the warm-up gradients; following TAROT~\citep{feng2025tarot}, we whiten and normalize the projected gradients to obtain compact features $\bar{\boldsymbol{\phi}}(z)$ that define the ground cost for selection.
This feature construction is shared preprocessing for gradient-based targeted instruction data selection methods, with details provided in Supplement Section~A.
\textbf{Step~3 (SROT for data selection).}
We internalize selection into a semi-relaxed OT problem. We construct a cost matrix $\mathbf{C}$ and solve SROT, which induces a source weight vector $\mathbf{w}$ under full target coverage. We select the Top-$k$ samples according to $\mathbf{w}$ as the training subset and fine-tune the LLM on the selected data. We next introduce the SROT formulation and solver, then discuss the concentration parameter $c$. Complexity and runtime analyses are provided in Supplement Section~B.

\subsection{Semi-Relaxed Optimal Transport}
\label{sec:srot}

\begin{figure*}[t]
    \centering
    \includegraphics[width=0.65\textwidth]{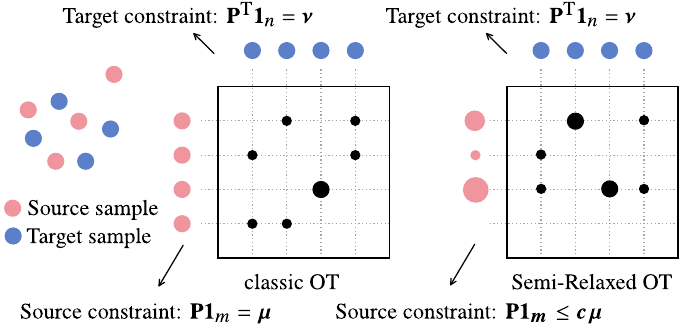}
    \caption{Classic OT fixes both marginals, whereas SROT fixes the target marginal and relaxes the source marginal under $\mathbf{w}\le c\mu$, allowing controlled concentration on relevant source samples.}
    \label{fig:SROT}
\end{figure*}

We introduce SROT to compute a globally coupled transport plan for data selection.
The target marginal is fixed for full coverage, while relaxing the source marginal permits selection and the upper bound controls concentration.

\paragraph{Cost matrix.}
We define the cost matrix using the squared Euclidean distance in the projected gradient space, consistent with the 2-Wasserstein geometry:
\begin{equation*}
\mathbf{C}_{ij} := \left\lVert \bar{\boldsymbol{\phi}}(z_i)-\bar{\boldsymbol{\phi}}(\tilde z_j)\right\rVert_2^2,
\quad i\in[n],\ j\in[m].
\end{equation*}
We define SROT as follows.
\begin{definition}[Semi-Relaxed Optimal Transport (SROT)]
Let $n,m\in\mathbb{N}$. Given a cost matrix $\mathbf{C}\in\mathbb{R}^{n\times m}$, source weights $\mu\in\Delta_n$, target weights $\nu\in\Delta_m$, and a capacity parameter $c\ge 1$, define the capacity vector as $\boldsymbol{\zeta}:=c\,\mu$.
The \emph{Semi-Relaxed Optimal Transport (SROT)} problem is the following linear program:
\begin{equation}
\label{eq:def_srot}
\min_{\mathbf{P}\ge 0}\ \langle \mathbf{C},\mathbf{P}\rangle
\quad \text{s.t.}\quad
\mathbf{P}^\top \mathbf{1}_n=\nu,\qquad
\mathbf{P}\mathbf{1}_m \le \boldsymbol{\zeta}.
\end{equation}
\label{def:srot}
\end{definition}

\paragraph{Interpretation: Asymmetric constraints for full coverage and selective sparsity.}
The core design of SROT lies in its asymmetric marginal constraints, tailored specifically for targeted instruction data selection.
First, the equality constraint $\mathbf{P}^\top \mathbf{1}_n=\nu$ strictly enforces \textbf{full target coverage}: all target mass must be transported, ensuring that the selected data fully explains the target distribution.
Crucially, this distinguishes SROT from standard relaxations like Unbalanced OT (UOT)~\citep{chizat2018scaling,sejourne2019sinkhorn} or Partial OT (POT)~\citep{figalli2010optimal,caffarelli2010free}.
While valid for other tasks, UOT and POT relax the target marginal and may detrimentally ignore ``hard-to-match'' target samples. SROT avoids this by fixing the target marginal (see Supplement Section~C for a detailed comparison).

On the source side, the relaxed source constraint $\mathbf{P}\mathbf{1}_m \le c\,\mu$ enables subset selection. It induces a soft selection vector:
\begin{equation*}
\mathbf{w} \;:=\; \mathbf{P}\mathbf{1}_m \in \mathbb{R}_+^n.
\end{equation*}
The capacity constraint $\mathbf{w}\le c\,\mu$ allows the source distribution to concentrate on a small, high-utility subset of source points, providing the necessary mechanism for data selection.

\paragraph{Solving SROT efficiently.}
We solve SROT efficiently through a two-loop algorithm. We first solve the \emph{entropy-regularized SROT} problem:
\begin{align}
\min_{\mathbf{P}\ge 0}\ &\langle \mathbf{C}, \mathbf{P}\rangle
+\gamma \big\langle \mathbf{P}, \log(\mathbf{P})-\mathbf{1}_{n\times m}\big\rangle
\quad \notag\\
&\text{s.t.}\quad
\mathbf{P}^{\top}\mathbf{1}_{n}=\nu,\ \ \mathbf{P}\mathbf{1}_{m} \le \boldsymbol{\zeta},
\label{eq:entropy_srot}
\end{align}
which can be solved efficiently by Sinkhorn scaling and accelerated first-order updates on the dual variables~\citep{cuturi2013sinkhorn,beck2009fast}. We provide the dual derivation and convergence proof in Supplement Section~D.1.

\begin{theorem}[Entropic SROT solver convergence]
\label{thm:main_solver_convergence}
Assume $\gamma>0$, $\nu\succ \mathbf{0}$, $\mu\succ \mathbf{0}$, and $c>1$.
For each fixed entropic SROT subproblem \eqref{eq:entropy_srot}, the primal transport plans induced by the dual iterates converge to the unique optimum of the entropic SROT problem.
\end{theorem}

However, high entropic regularization $\gamma$ often yields a dense coupling, resulting in non-discriminative weights $\mathbf{w}$. To address this, we adopt a \emph{Bregman proximal-point} scheme, which iteratively refines the solution to approximate the unregularized problem:
\begin{equation}
\mathbf{P}^{(\ell+1)}
=
\arg\min_{\mathbf{P}\in\mathcal{U}}\ 
\langle \mathbf{C},\mathbf{P}\rangle
+\gamma\,\mathcal{B}_{\mathrm{ent}}\!\left(\mathbf{P}\,\|\,\mathbf{P}^{(\ell)}\right),
\label{eq:srot_outer}
\end{equation}
where $\mathcal{B}_{\mathrm{ent}}(\mathbf{P}\|\mathbf{P}') = \langle \mathbf{P}, \log(\mathbf{P}\oslash \mathbf{P}') - \mathbf{1} \rangle + \langle \mathbf{P}', \mathbf{1} \rangle$ is the entropy-induced Bregman divergence, and $\mathcal{U}$ denotes the feasible set of \eqref{eq:def_srot}.

\paragraph{From Bregman outer loop to Algorithm~\ref{alg:srot_solver}.}
Expanding the objective in \eqref{eq:srot_outer} reveals that the proximal step is equivalent to solving an entropy-regularized problem with a modified cost:
\begin{align*}
\langle \mathbf{C},\mathbf{P}\rangle
+\gamma\mathcal{B}_{\mathrm{ent}}(&\mathbf{P}\|\mathbf{P}^{(\ell)}) = \sum_{ij} ( C_{ij} - \gamma \log P^{(\ell)}_{ij} ) P_{ij} \\
&+ \gamma \sum_{ij} P_{ij} (\log P_{ij} - 1) + \text{const}.
\end{align*}

Thus, update \eqref{eq:srot_outer} reduces to:
\begin{equation}
\label{eq:recenter_cost}
\mathbf{P}^{(\ell+1)}
=
\arg\min_{\mathbf{P}\in\mathcal{U}}
\ \langle \mathbf{C}^{(\ell)},\mathbf{P}\rangle
+\gamma\big\langle \mathbf{P},\log(\mathbf{P})-\mathbf{1}\big\rangle,
\end{equation}
where $\mathbf{C}^{(\ell)} = \mathbf{C}-\gamma\log(\mathbf{P}^{(\ell)})$.
This two-loop structure repeatedly solves entropic problems with progressively updated costs, steering the solution toward the unregularized optimizer while retaining efficient Sinkhorn scaling in each inner solve.
Algorithm~\ref{alg:srot_solver} summarizes the resulting two-loop solver.

\begin{algorithm}[t]
\caption{SROT solver}
\label{alg:srot_solver}
\begin{algorithmic}[1]
\REQUIRE Cost matrix $\mathbf{C}\in\mathbb{R}^{n\times m}$; source weights $\mu\in\Delta_n$; target weights $\nu\in\Delta_m$;
capped source weights $\boldsymbol{\zeta}=c\mu$;
regularization $\gamma>0$; step size $\eta=\gamma$;
iterations $L_{\mathrm{out}}$; inner iterations $L_{\mathrm{in}}$.
\ENSURE selection weights $\mathbf{w}$.

\STATE Initialize $\mathbf{P}^{(0)} \leftarrow \mu\nu^\top$, \quad $\boldsymbol{\beta}^{(0)}\leftarrow \mathbf{0}_n$.
\FOR{$\ell=0,1,\dots,L_{\mathrm{out}}-1$}
    \STATE $\mathbf{C}^{(\ell)} \leftarrow \mathbf{C}- \gamma\log(\mathbf{P}^{(\ell)})$
    \STATE $\mathbf{K}^{(\ell)}\leftarrow \exp\!\big(-\mathbf{C}^{(\ell)}/\gamma\big)$

    \STATE Initialize $\boldsymbol{\beta}^{0}\leftarrow \boldsymbol{\beta}^{(\ell)}$, $\boldsymbol{\xi}^{0}\leftarrow \boldsymbol{\beta}^{(\ell)}$, $t_0\leftarrow 1$
    \FOR{$k=0,1,\dots,L_{\mathrm{in}}-1$}
        \STATE $\mathbf{u}^{k}\leftarrow \exp(-\boldsymbol{\xi}^{k}/\gamma)$
        \STATE $\mathbf{v}^{k}\leftarrow \nu\oslash\big((\mathbf{K}^{(\ell)})^\top\mathbf{u}^{k}\big)$
        \STATE $\boldsymbol{\beta}^{k+1}\leftarrow \big[\boldsymbol{\xi}^{k}-\eta(\boldsymbol{\zeta}-\mathbf{u}^{k}\odot(\mathbf{K}^{(\ell)}\mathbf{v}^{k}))\big]_+$
        \STATE $t_{k+1}\leftarrow \frac{1+\sqrt{1+4t_k^2}}{2}$
        \STATE $\boldsymbol{\xi}^{k+1}\leftarrow \boldsymbol{\beta}^{k+1}+\frac{t_k-1}{t_{k+1}}\big(\boldsymbol{\beta}^{k+1}-\boldsymbol{\beta}^{k}\big)$
    \ENDFOR

    \STATE $\boldsymbol{\beta}^{(\ell+1)}\leftarrow \boldsymbol{\beta}^{L_{\mathrm{in}}}$
    \STATE $\mathbf{u}^{(\ell+1)}\leftarrow \exp(-\boldsymbol{\beta}^{(\ell+1)}/\gamma)$
    \STATE $\mathbf{v}^{(\ell+1)}\leftarrow \nu\oslash\big((\mathbf{K}^{(\ell)})^\top\mathbf{u}^{(\ell+1)}\big)$
    \STATE $\mathbf{P}^{(\ell+1)} \leftarrow
    \mathbf{D}(\mathbf{u}^{(\ell+1)})\,\mathbf{K}^{(\ell)}\,\mathbf{D}(\mathbf{v}^{(\ell+1)})$
  
\ENDFOR
\STATE $\mathbf{w}\leftarrow \mathbf{P}^{(L_{\mathrm{out}})}\mathbf{1}_m$
\STATE \textbf{return} $\mathbf{w}$
\end{algorithmic}
\end{algorithm}

The outer-loop guarantee below concerns the limiting regime in which each entropic subproblem is solved to its optimizer; finite $L_{\mathrm{in}}$ gives the practical approximation in Algorithm~\ref{alg:srot_solver}.

\begin{theorem}[Bregman refinement toward unregularized SROT]
\label{thm:main_outer_convergence}
Assume $\gamma>0$, $\nu\succ\mathbf{0}$, $\mu\succ\mathbf{0}$, and $c>1$, and initialize $\mathbf{P}^{(0)}=\mu\nu^\top$.
At each outer iteration, let $\mathbf{P}^{(\ell+1)}$ be the optimizer of the entropic subproblem \eqref{eq:recenter_cost}, equivalently the limit obtained by running the inner solver in Theorem~\ref{thm:main_solver_convergence} to convergence.
Then the outer-loop iterates $\{\mathbf{P}^{(\ell)}\}_{\ell\ge 0}$ converge to an optimal solution of the unregularized SROT problem \eqref{eq:def_srot}.
\end{theorem}
This result follows from the Bregman proximal-point convergence analysis of \citet{xie2020fast}; detailed discussion is provided in Supplement Section~D.2.

\paragraph{Final subset selection.}
We apply the SROT solver (Algorithm~\ref{alg:srot_solver}) to the cost matrix $\mathbf{C}$ to obtain the global source weight vector $\mathbf{w}$. Finally, we form a $k$-sample training subset by selecting the top-$k$ entries of $\mathbf{w}$:
\begin{equation*}
\mathcal{S}_{\mathrm{sel}}:=\mathrm{TopK}(\mathbf{w},k).
\end{equation*}
We next analyze the quality of this rounded subset and the effect of matching in gradient space.

\subsection{Why SROT Helps Selection}
\label{sec:srot_advantage}
The solver results above show that SROT optimizes a well-defined convex relaxation and refines the regularized solution toward the original SROT objective. We next explain why the resulting source weights are useful for targeted instruction data selection.

\paragraph{Near-optimal Top-$k$ rounding.}
SROT produces soft source weights and then rounds them into a hard subset. Let $\mathsf{OPT}_k$ denote the minimum OT cost among all uniform $k$-subsets. The following result bounds the rounding gap; the proof is provided in Supplement Section~D.3.

\begin{theorem}[Top-$k$ rounding regret]
\label{thm:main_rounding_regret}
Assume $\mu=\frac{1}{n}\mathbf{1}_n$, choose $c=n/k$, and suppose $0\le C_{ij}\le C_{\max}$.
Let $\mathbf{P}^\star$ be an optimal SROT plan, $\mathbf{w}^\star=\mathbf{P}^\star\mathbf{1}_m$, $\mathcal{S}_{\mathrm{sel}}=\mathrm{TopK}(\mathbf{w}^\star,k)$, and $\delta_k=1-\sum_{i\in \mathcal{S}_{\mathrm{sel}}}w_i^\star$.
Then, with $\mu_{\mathrm{sel}}$ denoting the uniform distribution over $\mathcal{S}_{\mathrm{sel}}$,
\begin{equation*}
0\le
\mathcal{W}(\mu_{\mathrm{sel}},\nu)-\mathsf{OPT}_k
\le
C_{\max}\delta_k .
\end{equation*}
\end{theorem}

Theorem~\ref{thm:main_rounding_regret} shows that the subset selected by SROT has a bounded gap to the optimal $k$-subset under the OT objective. The gap is at most $C_{\max}\delta_k$, and therefore becomes small when the SROT solution concentrates most of its mass on the selected entries.

\paragraph{Why gradient-space OT matters.}
SROT matches source and target examples in a gradient-induced feature space.
The following result provides a one-step optimization justification for this design.
Let $g_\theta(z):=\nabla_\theta \ell(\theta;z)$ denote the gradient of a sample loss, and let
$\varepsilon_{\nu}(\theta):=\mathbb{E}_{z\sim\nu}[\ell(\theta;z)]$ be the target risk.
For a selected source distribution $\mu_S$, define $W_{2,\theta}(\mu_S,\nu)$ as the 2-Wasserstein distance between the induced gradient distributions $\{g_\theta(z):z\sim\mu_S\}$ and $\{g_\theta(\tilde z):\tilde z\sim\nu\}$ with squared Euclidean ground cost.

\begin{theorem}[One-step target-risk bound]
\label{thm:target_risk_bound}
Assume $\ell(\theta;z)$ is $L$-smooth in $\theta$ for all $z$.
Let $\theta'=\theta-\eta\,\mathbb{E}_{z\sim\mu_S}[g_\theta(z)]$ with $\eta\le 1/L$.
Then
\begin{equation}
\label{eq:target_risk_bound}
\varepsilon_{\nu}(\theta')
\le
\varepsilon_{\nu}(\theta)
-\frac{\eta}{2}\left\|\nabla \varepsilon_{\nu}(\theta)\right\|_2^2
+\frac{\eta}{2} W_{2,\theta}^2(\mu_S,\nu).
\end{equation}
\end{theorem}

Theorem~\ref{thm:target_risk_bound} shows that, under a local smoothness approximation, reducing the Wasserstein distance between selected-source and target gradient distributions tightens an upper bound on the target risk after one update.
This provides a direct mechanism linking the SROT distribution-matching objective to target loss descent.
The proof is given in Supplement Section~D.4.

\subsection[Choice of Parameter c]{Choice of Parameter $c$}
\label{sec:choose_c}
In the SROT formulation, the parameter $c$ directly controls the concentration of mass: it limits how much weight a single source point can accumulate relative to its prior probability $\mu_i$:
\[
0\le w_i \le c\,\mu_i .
\]
A smaller $c$ enforces a tighter cap, compelling the mass to spread across more source points and yielding a less sparse $\mathbf{w}$; conversely, a larger $c$ relaxes the cap, allowing mass to concentrate on fewer points, thereby promoting sparsity in the selected subset.

\paragraph{Default mapping from selection ratio to $c$.}
In our standard setting, we employ uniform priors $\mu=\frac{1}{n}\mathbf{1}_n$ and $\nu=\frac{1}{m}\mathbf{1}_m$. Consequently, the capacity constraint simplifies to $0\le w_i\le c/n$ for all $i$. Since $\mathbf{1}_n^\top\mathbf{w}=1$, the Pigeonhole Principle implies that at least $\lceil n/c\rceil$ source points must carry nonzero mass to sum up to 1. Equivalently, $c$ determines the minimum active support size: a larger $c$ permits sharper concentration, while a smaller $c$ forces a broader support. Since our goal is to select a specific fraction $\rho\in(0,1]$ of the source data, we propose a heuristic to set $c$ as $c:=1/\rho$.
This choice imposes that at least $\lceil\rho n\rceil$ source points must have nonzero weights, aligning the minimum support size with the intended selection budget up to integer rounding. More broadly, SROT can be viewed as a natural extension of classical OT: by relaxing only the source marginal through $c$, it forms a continuous bridge from balanced OT to nearest-neighbor retrieval.
The following remarks make these two limiting regimes explicit.

\begin{remark}[Connection to classical OT]
When $c=1$, the capacity constraint $\mathbf{w} \le \mu$ forces $\mathbf{w}=\mu$. In this regime, SROT reduces to the standard balanced OT problem.
\end{remark}

\begin{remark}[Connection to Nearest-Neighbor]
Under a uniform source prior, fix a nearest source neighbor $i^\star(j)\in\arg\min_i \mathbf{C}_{ij}$ for each target point. The corresponding nearest-neighbor plan is feasible whenever
\[
c \ge n\max_i\sum_{j:i^\star(j)=i}\nu_j.
\]
In particular, $c\ge n$ is a distribution-independent sufficient condition. In this regime, each target mass can be transported entirely to a closest source neighbor, so SROT admits a nearest-neighbor retrieval solution.
\end{remark}

\section{Experiments}
\label{sec:experiments}

In this section, we evaluate SROT on targeted instruction tuning benchmarks. We first describe the experimental setup and then present the main results compared to representative baselines. We then analyze simple selector diagnostics and the redundancy and coverage of selected subsets. Optimization dynamics of the SROT solver are analyzed in Supplement Section~E. All experiments are conducted on NVIDIA H100 GPUs.
Unless otherwise specified, we highlight the best or tied-best result for each metric under the same setting in \textbf{bold}.
\textcolor{black}{The official implementation is available at \url{https://github.com/ChengshuoDu/SROT}.}

\subsection{Experimental Setup}
\label{sec:exp_setup}

\begin{table}[tbp]
    \centering
    \small
    \setlength{\tabcolsep}{2.5pt}
    \begin{tabular}{@{}l c c c c@{}}
        \toprule
        Method & BBH & MMLU & \shortstack{TyDiQA\\F1} & \shortstack{TyDiQA\\EM} \\
        \midrule
        \multicolumn{5}{c}{\textbf{Llama-3-8B}} \\
        \midrule
        Random & \hlnew{0.6173} & \hlnew{0.6515} & \hlnew{67.46} & \hlnew{49.91} \\
        LESS & \hlnew{0.6296} & \hlnew{0.6516} & \hlnew{69.58} & \hlnew{53.84} \\
        TAROT & \hlnew{0.6420} & \hlnew{0.6541} & \hlnew{70.48} & \hlnew{53.23} \\
        \textbf{SROT} & \hlnew{\textbf{0.6667}} & \hlnew{\textbf{0.6543}} & \hlnew{\textbf{71.31}} & \hlnew{\textbf{54.65}} \\
        \midrule
        \multicolumn{5}{c}{\textbf{Qwen2.5-7B}} \\
        \midrule
        Random & \hlnew{0.6543} & \hlnew{0.7411} & \hlnew{70.41} & \hlnew{53.92} \\
        LESS & \hlnew{0.6667} & \hlnew{0.7412} & \hlnew{71.52} & \hlnew{54.60} \\
        TAROT & \hlnew{0.6543} & \hlnew{0.7421} & \hlnew{71.35} & \hlnew{53.94} \\
        \textbf{SROT} & \hlnew{\textbf{0.6790}} & \hlnew{\textbf{0.7428}} & \hlnew{\textbf{72.31}} & \hlnew{\textbf{55.83}} \\
        \bottomrule
    \end{tabular}
    \caption{Performance at 5\% data. LESS follows its original label-conditioned setup; the other selectors do not use subtask labels.}
    \label{tab:main_results}
\end{table}

\textbf{Datasets.} Following the standard setting in LESS~\citep{xia2024less} and TAROT~\citep{feng2025tarot}, our source training pool $\mathcal{D}_s$ consists of a combination of four widely used datasets: FLAN V2~\citep{longpre2023flan}, CoT~\citep{wei2022chain}, OpenAssistant 1~\citep{kopf2023openassistant}, and Dolly~\citep{conover2023free}, as detailed in~\citet{wang2023far}.
For evaluation, we use three diverse benchmarks representing different capabilities: \textbf{MMLU}~\citep{hendrycks2020measuring} for general knowledge, \textbf{TyDiQA}~\citep{clark2020tydi} for multilingual question answering, and \textbf{BBH}~\citep{suzgun2023challenging} for reasoning. We report accuracy on BBH and MMLU, and standard token-level F1 score and Exact Match on TyDiQA. The detailed dataset statistics, metric definitions, and hyperparameter settings are provided in Supplement Section~F.

\textbf{Models.} We conduct experiments on two representative Large Language Models: \textbf{Llama-3-8B}~\citep{grattafiori2024llama} and \textbf{Qwen2.5-7B}~\citep{yang2024qwen}.

\textbf{Gradient Features and SROT Setup.}
Consistent with previous influence-based methods, we use a low-rank gradient projection strategy.
Specifically, we perform a warm-up training on a random 5\% subset of the source data for a few epochs. We record one checkpoint per epoch. We compute the gradient features at these checkpoints for both source and target validation data to construct the cost matrices.
For the downstream comparison, each baseline follows its method-specific selection setup; in particular, LESS retains its label-conditioned setting. Only the auxiliary selector diagnostics and same-feature comparisons use identical whitened and normalized gradient features to isolate the selection objective.
For SROT, the concentration parameter $c$ is set as $1/\rho$.

\textbf{Baselines.} We compare SROT with:
(1) \textbf{Random Selection}: Uniformly sampling data from the source pool.
(2) \textbf{LESS}~\citep{xia2024less}: A strong influence-based method that selects data based on gradient similarity using a validation set.
(3) \textbf{TAROT}~\citep{feng2025tarot}: A baseline that iteratively selects samples to minimize the optimal transport distance in a greedy manner.

\begin{hlblock}
\textbf{Runs and seeds.} All reported results are averaged over three fine-tuning runs with different random seeds by default; given the warm-up model, selection is deterministic for all methods except Random. Standard deviations for the main results and significance tests are provided in the supplement.
\end{hlblock}

\subsection{Main Results}
\label{sec:main_results}

\textbf{SROT consistently outperforms baselines.}
Table~\ref{tab:main_results} reports the performance of different methods when selecting 5\% of the training data under the standard setting described in Supplement Section~F. SROT consistently performs strongly across tasks for both Llama-3 and Qwen models, with multiple top-ranked results. Compared to LESS, which relies on independent scoring, SROT effectively captures global data interactions through the transport formulation, leading to substantial gains.

\begin{hlblock}
\textbf{Additional simple selection baselines.} As a diagnostic, we also compare SROT with Similarity Selection (SS) and K-means on the same processed gradient features; SROT outperforms both, indicating that the coupled transport objective contributes beyond simple similarity- or clustering-based selection (see the supplement).
\end{hlblock}

\subsection{Subset Redundancy and Coverage}
\label{sec:diversity_coverage}

We next analyze whether the selected subsets exhibit the interaction-aware behavior intended by SROT.
We report two diversity metrics: average pairwise similarity (APS), which measures redundancy among selected samples, and cluster coverage (CC), which measures whether selected samples cover the source feature space.
To define CC, we cluster the source pool into $M$ clusters $\mathcal{C}_1,\ldots,\mathcal{C}_M$.
The two metrics are defined as
\[
\begin{aligned}
\mathrm{APS}(\mathcal{S}_{\mathrm{sel}})
&=
\frac{2}{k(k-1)}
{\textstyle\sum_{1\le i<j\le k}}
\cos\!\left(\bar{\boldsymbol{\phi}}(z_i),\bar{\boldsymbol{\phi}}(z_j)\right),\\
\mathrm{CC}(\mathcal{S}_{\mathrm{sel}})
&=
\frac{1}{M}{\textstyle\sum_{m=1}^M}
\mathbb{I}\{\mathcal{S}_{\mathrm{sel}}\cap \mathcal{C}_m\neq\emptyset\},
\end{aligned}
\]
where lower APS indicates less redundancy and higher CC indicates broader coverage.

\paragraph{Measurement space.} We report APS and CC in a common processed gradient space, so all selected subsets are evaluated under the same geometry. We further verify in Supplement Section~G.1 that the comparison is \hlsix{broadly} consistent in a model-agnostic semantic space (off-the-shelf sentence embeddings) \hlsix{and in an unwhitened gradient space}, so the observed advantage of SROT is not specific to any single geometry.

Table~\ref{tab:diversity_metrics} shows that SROT achieves consistently lower APS and higher CC than LESS and TAROT across models and target tasks.
This supports the intended mechanism of SROT: it selects target-relevant samples while avoiding redundant concentration around a few local neighborhoods.

\begin{table}[tbp]
    \centering
    \small
    \setlength{\tabcolsep}{2.5pt}
    \begin{tabular}{@{}l c c c@{}}
        \toprule
        Method & BBH & MMLU & TyDiQA \\
        \midrule
        \textbf{SROT} & \textbf{0.0003} / \textbf{0.98} & \textbf{0.0004} / \textbf{0.96} & \textbf{0.0005} / \textbf{0.98} \\
        LESS  & 0.0120 / 0.94 & 0.0264 / 0.94 & 0.0879 / 0.88 \\
        TAROT & 0.0039 / \textbf{0.98} & 0.0042 / \textbf{0.96} & 0.0044 / 0.94 \\
        \bottomrule
    \end{tabular}
    \caption{Diversity on Llama-3-8B (APS$\downarrow$/CC$\uparrow$; gradient space, $M=50$).}
    \label{tab:diversity_metrics}
\end{table}

\subsection{Additional Analyses}
\label{app:additional_analyses}

\textbf{Projection dimensions.}
SROT computes data selection scores from projected gradient representations.
To assess sensitivity to this projection, we fix all other settings and use a dimension of 4096.
Table~\ref{tab:dim4096_results} reports the resulting performance on BBH, MMLU, and TyDiQA for both Llama-3-8B and Qwen2.5-7B.

\textbf{Performance across different selection ratios.}
Table~\ref{tab:qwen_percentage} reports BBH/MMLU accuracy and TyDiQA F1/EM under varying selection ratios on Qwen2.5-7B, with all other settings fixed.
Across these ratios, SROT remains competitive with full-data training and often surpasses it, indicating that SROT prioritizes informative samples early and achieves strong performance with substantially less data.

\begin{hlblock}
\textbf{Transferability of selected data.} We also evaluate cross-backbone transfer: warm-up and data selection are performed on Qwen2.5-7B, after which Llama-3-8B is fine-tuned on the selected subset. Table~\ref{tab:transfer_llama_to_qwen} shows that SROT remains competitive in this setting, indicating that the selected subsets transfer across backbones.
\end{hlblock}

\begin{table}[tbp]
    \centering
    \small
    \setlength{\tabcolsep}{3.5pt}
    \begin{tabular}{@{}l c c c c@{}}
        \toprule
        Method & BBH & MMLU & TyDiQA F1 & TyDiQA EM \\
        \midrule
        Random & \hlred{\textbf{0.6296}} & \hlnew{0.6502} & \hlnew{63.12} & \hlnew{46.95} \\
        LESS   & \hlnew{0.5926} & \hlnew{\textbf{0.6529}} & \hlnew{70.06} & \hlnew{51.69} \\
        TAROT  & \hlnew{0.6173} & \hlnew{0.6523} & \hlnew{68.52} & \hlnew{51.71} \\
        \textbf{SROT} & \hlnew{\textbf{0.6296}} & \hlnew{\textbf{0.6529}} & \hlnew{\textbf{70.39}} & \hlnew{\textbf{53.96}} \\
        \bottomrule
    \end{tabular}
    \caption{\hlnewtext{Cross-backbone transfer: warm-up and selection on Qwen2.5-7B, instruction tuning on Llama-3-8B (5\% ratio).}}
    \label{tab:transfer_llama_to_qwen}
\end{table}

\textbf{Warm-up and capacity sensitivity.}
SROT is stable across the tested warm-up ratios and values of $c$ (Supplement Section~G.2); the full histograms in Section~G.4 confirm that larger $c$ concentrates the source weights, while $c=1$ recovers balanced OT.

\begin{table}[tbp]
    \centering
    \small
    \setlength{\tabcolsep}{2.5pt}
    \begin{tabular}{@{}l l c c c c@{}}
        \toprule
        Model & Method & BBH & MMLU & \shortstack{TyDiQA\\F1} & \shortstack{TyDiQA\\EM} \\
        \midrule
        Llama & Random & \hlnew{\textbf{0.6296}} & \hlnew{0.6485} & 66.45 & 49.44 \\
        Llama & LESS & \hlnew{\textbf{0.6296}} & \hlnew{0.6497} & \hlnew{67.78} & \hlnew{50.86} \\
        Llama & TAROT & \hlnew{\textbf{0.6296}} & \hlnew{0.6496} & \hlnew{69.77} & \hlnew{51.99} \\
        Llama & \textbf{SROT} & \hlnew{\textbf{0.6296}} & \hlnew{\textbf{0.6535}} & \hlnew{\textbf{71.86}} & \hlnew{\textbf{55.52}} \\
        \midrule
        Qwen & Random & \hlred{0.6296} & 0.7409 & 68.99 & 52.67 \\
        Qwen & LESS & \hlnew{\textbf{0.6667}} & \hlnew{0.7413} & \hlnew{71.50} & \hlnew{54.63} \\
        Qwen & TAROT & \hlnew{0.5679} & \hlnew{0.7408} & \hlnew{71.52} & \hlnew{55.02} \\
        Qwen & \textbf{SROT} & \hlnew{\textbf{0.6667}} & \textbf{0.7420} & \hlnew{\textbf{72.60}} & \hlnew{\textbf{55.79}} \\
        \bottomrule
    \end{tabular}
    \caption{Results under projection dimension $p=4096$. LESS follows its original label-conditioned setup; the other selectors do not use subtask labels.}
    \label{tab:dim4096_results}

\medskip

\centering
\small
\setlength{\tabcolsep}{1.7pt}
\begin{tabular}{@{}c l c c c c c@{}}
\toprule
$\rho$ & Metric & SROT & TAROT & LESS & Rand. & Full \\
\midrule
\multirow{4}{*}{20\%}
& BBH  & \hlnew{\textbf{0.6914}} & \hlnew{0.6790} & \hlnew{\textbf{0.6914}} & 0.6667 & 0.6667 \\
& MMLU & \hlnew{\textbf{0.7425}} & 0.7415 & \hlnew{0.7422} & \hlnew{0.7415} & 0.7420 \\
& F1   & \hlnew{\textbf{72.85}} & 71.17 & 72.27 & \hlnew{69.65} & 67.85 \\
& EM   & \hlnew{\textbf{55.91}} & 55.09 & 54.50 & \hlnew{51.82} & 49.89 \\
\midrule
\multirow{4}{*}{50\%}
& BBH  & \hlnew{\textbf{0.7037}} & \hlnew{0.6667} & \hlnew{0.6914} & \hlnew{0.6667} & 0.6667 \\
& MMLU & \hlnew{\textbf{0.7423}} & 0.7418 & 0.7408 & \hlnew{0.7400} & 0.7420 \\
& F1   & \hlnew{\textbf{72.39}} & \hlnew{70.72} & 69.39 & \hlnew{69.35} & 67.85 \\
& EM   & \hlnew{\textbf{55.18}} & \hlnew{54.27} & 50.68 & \hlnew{50.49} & 49.89 \\
\bottomrule
\end{tabular}
\caption{Results under different selection ratios on Qwen2.5-7B.}
\label{tab:qwen_percentage}
\end{table}

\section{Conclusion}
We introduced SROT, a semi-relaxed OT formulation that internalizes targeted instruction data selection into a single globally coupled transport problem.
By fixing the target marginal while capping a relaxed source marginal, SROT preserves full target coverage, concentrates mass on relevant examples, and limits redundant source selections.
Our analysis establishes convergence of the solver and its Bregman refinement, bounds the regret of Top-$k$ rounding, and links gradient-space OT matching to target-risk descent.
Across tasks and backbones, SROT yields lower redundancy, broader coverage, and stronger downstream performance than influence-based and OT baselines.
These results establish semi-relaxed transport as a principled tool for efficient, target-aware instruction tuning.

\begingroup
\let\SROTOriginalBibitem\bibitem
\renewcommand{\bibitem}[2][]{%
  \color{black}\SROTOriginalBibitem[#1]{#2}%
  \def\SROTCurrentBibkey{#2}%
  \def\SROTCorrectedBibkey{radford2019language}%
  \ifx\SROTCurrentBibkey\SROTCorrectedBibkey\color{black}\fi
  \def\SROTCorrectedBibkey{wei2022chain}%
  \ifx\SROTCurrentBibkey\SROTCorrectedBibkey\color{black}\fi
}
\bibliography{reference}
\endgroup
\end{document}


\onecolumn
\makeatletter
\begingroup
\renewcommand{\thefootnote}{\fnsymbol{footnote}}
\@maketitle
\@thanks
\endgroup
\setcounter{footnote}{0}
\makeatother
\suppressfloats[t]

\appendix

\section{Gradient Feature Construction}
\label{app:feature_processing}
This section provides the full feature-processing details used to construct the SROT ground cost.
The construction follows the projected-gradient pipeline of LESS~\citep{xia2024less} and the whitening-normalization design of TAROT~\citep{feng2025tarot}.

\paragraph{Warm-up and checkpoints.}
Let $\theta_0$ denote the base model parameters, and let $\psi$ denote the trainable parameters of a chosen fine-tuning recipe.
We run a short warm-up on a small random subset of the source pool $\mathcal{D}_s$ and record $R$ checkpoints $\{\psi^{(r)}\}_{r=1}^R$.

\paragraph{Per-sample gradient features.}
For any sample $z$ (either source $z_i\in\mathcal{D}_s$ or target $\tilde z_j\in\mathcal{D}_t$), we aggregate checkpoint gradients as
\begin{equation*}
\mathbf{g}(z)\ := \sum_{r=1}^{R} \nabla_{\psi}\,\ell\!\left(z;\theta_0,\psi^{(r)}\right)\ \in\ \mathbb{R}^{d}.
\end{equation*}
This preserves information from the warm-up trajectory while producing one compact representation per example for cost construction.

\paragraph{Random projection.}
We compress gradients using a fixed random projection matrix $\mathbf{Q}\in\mathbb{R}^{p\times d}$:
\begin{equation*}
\tilde{\mathbf{g}}(z)\ :=\ \mathbf{Q}\mathbf{g}(z)\ \in\ \mathbb{R}^{p},
\end{equation*}
where $p\ll d$.
We construct $\mathbf{Q}$ using the random projection scheme of~\citet{achlioptas2003database}, which approximately preserves pairwise distances while reducing the cost of distance computation.

{\color{black}
\paragraph{Whitening and normalization.}
Following TAROT~\citep{feng2025tarot}, we jointly whiten the projected source and target gradient features. We compute a shared mean and covariance from their concatenation:
\begin{equation*}
\bar{\mathbf{g}}\ :=\ \frac{1}{n+m}\left(\sum_{z\in\mathcal{D}_s}\tilde{\mathbf{g}}(z)+\sum_{z\in\mathcal{D}_t}\tilde{\mathbf{g}}(z)\right),
\end{equation*}
\begin{equation*}
\mathbf{\Sigma}\ :=\ \frac{1}{n+m}\sum_{\mathcal{D}\in\{\mathcal{D}_s,\mathcal{D}_t\}}\sum_{z\in\mathcal{D}}\bigl(\tilde{\mathbf{g}}(z)-\bar{\mathbf{g}}\bigr)\bigl(\tilde{\mathbf{g}}(z)-\bar{\mathbf{g}}\bigr)^\top.
\end{equation*}
We center both source and target features using this mean and apply the same covariance-based whitening transformation $\mathbf{W}$ to both. The resulting features are then L2-normalized:
\begin{equation*}
\boldsymbol{\phi}(z)\ :=\ \mathbf{W}\bigl(\tilde{\mathbf{g}}(z)-\bar{\mathbf{g}}\bigr),
\qquad
\bar{\boldsymbol{\phi}}(z)\ :=\ \frac{\boldsymbol{\phi}(z)}{\|\boldsymbol{\phi}(z)\|_2}.
\end{equation*}
The normalized features $\bar{\boldsymbol{\phi}}(z)$ are used to construct the SROT ground-cost matrix. Thus, the target validation features participate in estimating the whitening transformation.
\par}

\section{Complexity and Efficiency Analysis}
\label{app:complexity_efficiency}

\subsection{Computational Complexity}
\label{sec:complexity}
We analyze the complexity of the selection stage after gradient features have been computed.
This feature-computation stage is a shared offline cost for gradient-based targeted selectors such as LESS, TAROT, and SROT, and can be amortized when the same source pool is reused for multiple target tasks.
Let $n$ and $m$ denote the sizes of the source and target datasets, respectively.

\textbf{SROT.} Our semi-relaxed formulation solves one global transport problem. The cost is dominated by matrix-vector multiplications in the Sinkhorn scaling and dual-update iterations. With $L_{\text{SROT}}$ iterations, the total complexity is:
\begin{equation*}
    \mathcal{T}_{\text{SROT}} = \mathcal{O}(L_{\text{SROT}} \cdot nm).
\end{equation*}
This complexity is independent of the selection budget $k$, and has the same linear dependence on pairwise source-target costs as simple similarity scoring while preserving a coupled transport objective.

\textbf{Strict Greedy OT and Approximations.} A theoretically rigorous greedy approach must solve an OT problem $n$ times at each step to identify the globally optimal next sample. Selecting $k$ samples implies solving the OT problem $nk$ times. Assuming an efficient Sinkhorn solver per step, the complexity is:
\begin{equation*}
    \mathcal{T}_{\text{Greedy}} = \mathcal{O}(k \cdot L_{\text{iter}} \cdot n^2m).
\end{equation*}
Since $k$ is proportional to $n$, strict Greedy is computationally prohibitive.
To circumvent this cost, TAROT adopts a hybrid approximation that combines nearest-neighbor candidate retrieval with potential-based scoring.
After this approximation, TAROT has the same pairwise source-target order as SROT, up to solver and retrieval constants.
Thus, SROT has the same asymptotic pairwise-cost order as these practical methods, with different solver and retrieval constants.
Its advantage is that it keeps selection inside a globally coupled semi-relaxed OT formulation, thereby modeling sample interactions more directly from the OT perspective.

\subsection{Efficiency and Scalability Analysis}
\label{sec:efficiency}

We compare the selection-stage wall-clock time of SROT against LESS, TAROT, and strict Greedy OT after shared gradient features are available.
To enable controlled measurements across different source sizes, we generate synthetic source and target representations, which isolates selection-solver cost at controlled dimensions. We fix the target size to $m=200$ and use a 5\% selection budget $k=0.05n$.

\begin{figure}[!tbp]
    \centering
    \includegraphics[width=0.62\linewidth]{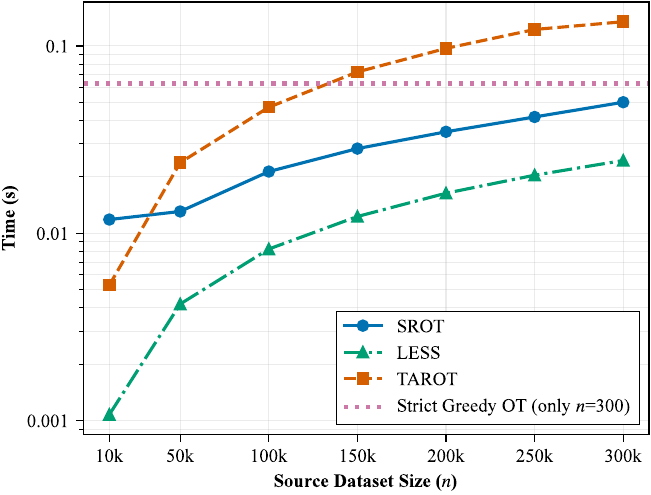}
    \caption{Selection-stage wall-clock time as the source pool size $n$ increases after shared gradient features are available. Strict Greedy OT becomes prohibitively slow already at small $n$, while SROT scales approximately linearly and preserves a globally coupled transport objective.}
    \label{fig:time_complexity}
\end{figure}

Figure~\ref{fig:time_complexity} shows that SROT scales near-linearly with $n$, consistent with the complexity analysis above. At $n=300$, strict Greedy OT already exhibits a runtime comparable to SROT at $n=200\mathrm{k}$.
LESS is faster because it scores source examples independently, but it does not model sample interactions.
The role of SROT is therefore to preserve an interaction-aware OT selection objective while keeping the selection stage practical.

\section{Comparison to Standard OT Relaxations}
\label{app:ot_relaxations}
This section compares SROT with other OT variants and explains why SROT is well suited to targeted instruction data selection.
\paragraph{Goal mismatch with targeted selection.}
Targeted instruction data selection requires full coverage of the target distribution while selecting only a small subset from a large source pool.
This corresponds to enforcing the target marginal exactly, while allowing the source marginal to deviate from its prior under an explicit capacity constraint.
Standard OT relaxations do not directly encode this asymmetric requirement.

\paragraph{Unbalanced OT (UOT).}
UOT typically relaxes marginal constraints on both sides by adding divergence penalties (e.g., KL divergence) to the objective~\citep{chizat2018scaling,sejourne2019sinkhorn}.
Consequently, the total transported mass becomes variable and is not guaranteed to equal 1. This means the transport plan might fail to cover the entire target distribution, effectively ignoring hard-to-match target samples rather than finding their best source matches.

\paragraph{Partial OT (POT).}
POT rigidly restricts the total transported mass to a fraction strictly less than $1$~\citep{figalli2010optimal,caffarelli2010free}.
While useful for matching subsets of equal size, in our context, this forces the model to discard a portion of the target dataset.
This contradicts the goal of targeted instruction data selection, where every target instruction is a validation signal that must be explained by the selected source data.

{\color{black}
\paragraph{Related OT methods.}
\citet{blondel2018smooth} study regularized OT formulations that yield sparse and group-sparse transport plans. \citet{xiao2024feature} use OT-based feature distribution matching to select coresets that approximate the full dataset. These studies provide related perspectives on transport sparsity and distribution-based selection, while our work focuses on matching source and target gradient distributions for targeted instruction data selection in SFT.
\par}

\paragraph{SROT.}
SROT introduces a strategic asymmetry: it enforces strict equality on the target marginal  while relaxing the source marginal via a capacity constraint. Unlike UOT, the total mass is fixed at 1; unlike POT, no target samples are dropped.
The capacity parameter $c$ then acts as the sole knob controlling the sparsity of the source support. Table~\ref{tab:ot_relaxation_compare} provides a systematic comparison of these constraints.

\begin{table}[t]
\centering
\small
\setlength{\tabcolsep}{4pt}
\begin{tabular}{@{}l c c c >{\raggedright\arraybackslash}p{0.22\textwidth}@{}}
\toprule
Formulation & \shortstack{Target\\marginal} & \shortstack{Source\\marginal} & \shortstack{Total\\mass} & Implication for selection \\
\midrule
Balanced OT & Equality ($=$) & Equality ($=$) & Fixed ($=1$) & No subset selection \\
UOT & Relaxed ($\approx$) & Relaxed ($\approx$) & Variable ($\ne 1$) & May under-cover targets \\
POT & Inequality ($\le$) & Inequality ($\le$) & Partial ($<1$) & May drop hard targets \\
\midrule
\textbf{SROT} & \textbf{Equality ($=$)} & \textbf{Capacity ($\le c\,\mu$)} & \textbf{Fixed ($=1$)} & \textbf{Full target coverage + Selection} \\
\bottomrule
\end{tabular}
\caption{Constraint comparison between classical OT relaxations and SROT.}
\label{tab:ot_relaxation_compare}
\end{table}

\section{Theoretical Analysis and Proofs}
\label{app:theory}
This section collects the detailed theoretical results and proofs for the SROT solver, outer-loop convergence, Top-$k$ rounding, and the target-risk bound.

\subsection{Solving Entropically Regularized SROT with Convergence Guarantee}
\label{app:entropy_srot}
This section explains how to solve the entropically regularized SROT problem via its dual formulation and provides a convergence proof showing that the algorithm converges to the true optimal solution.
\paragraph{Lagrangian.}
We introduce Lagrange multipliers $\boldsymbol{\alpha}\in\mathbb{R}^m$ for the equality constraint
$\mathbf{P}^{\top}\mathbf{1}_n=\nu$, and $\boldsymbol{\beta}\in\mathbb{R}^n_{\ge 0}$ for the inequality constraint
$\mathbf{P}\mathbf{1}_m \le \boldsymbol{\zeta}$.
The Lagrangian of the entropic SROT primal problem is given by:
\begin{equation}
\label{eq:lagrangian}
\mathcal{L}(\mathbf{P},\boldsymbol{\alpha},\boldsymbol{\beta})
=\ \langle \mathbf{C},\mathbf{P}\rangle
+\gamma\sum_{i,j}P_{ij}(\log P_{ij}-1)
+\boldsymbol{\alpha}^\top(\mathbf{P}^\top\mathbf{1}_n-\nu)
+\boldsymbol{\beta}^\top(\mathbf{P}\mathbf{1}_m-\boldsymbol{\zeta}).
\end{equation}

Let $\mathbf{D}(\mathbf{x})$ denote the diagonal matrix with the vector $\mathbf{x}$ on its diagonal.
We introduce the dual scaling factors:
\begin{equation*}
\mathbf{u} := \exp(-\boldsymbol{\beta}/\gamma) \in \mathbb{R}^n_+, \quad
\mathbf{v} := \exp(-\boldsymbol{\alpha}/\gamma) \in \mathbb{R}^m_+.
\end{equation*}
The Gibbs kernel is defined as $\mathbf{K}=\exp(-\mathbf{C}/\gamma)$.
Taking the derivative of \eqref{eq:lagrangian} w.r.t.\ $\mathbf{P}$ and setting it to zero yields:
\begin{equation}
\label{eq:scaling_solution}
\widetilde{\mathbf{P}}(\boldsymbol{\alpha},\boldsymbol{\beta})
=
\mathbf{D}(\mathbf{u})\,
\mathbf{K}\,
\mathbf{D}(\mathbf{v}).
\end{equation}

\paragraph{Dual Problem.}
Substituting \eqref{eq:scaling_solution} back into the Lagrangian leads to the dual problem:
\begin{equation}
\label{eq:dual_problem}
\min_{\boldsymbol{\alpha},\boldsymbol{\beta}}\ 
f(\boldsymbol{\alpha},\boldsymbol{\beta}) + \iota_{+}(\boldsymbol{\beta}),
\end{equation}
where
\begin{equation*}
f(\boldsymbol{\alpha},\boldsymbol{\beta})
:=
\gamma\,\mathbf{1}_n^\top \widetilde{\mathbf{P}}(\boldsymbol{\alpha},\boldsymbol{\beta})\,\mathbf{1}_m
+ \langle \boldsymbol{\alpha},\nu\rangle
+ \langle \boldsymbol{\beta},\boldsymbol{\zeta}\rangle,
\end{equation*}
and $\iota_{+}(\boldsymbol{\beta})$ is the indicator function for $\boldsymbol{\beta} \succeq 0$.

\paragraph{Reduced Objective.}
Let $\boldsymbol{\alpha}(\boldsymbol{\beta})$ denote the exact minimizer of $f(\boldsymbol{\alpha},\boldsymbol{\beta})$ w.r.t.\ $\boldsymbol{\alpha}$,
with the corresponding scaling variables
\begin{equation}
\label{eq:alpha_update}
\mathbf{u}(\boldsymbol{\beta})=\exp(-\boldsymbol{\beta}/\gamma),
\qquad
\mathbf{v}(\boldsymbol{\beta})=\nu\oslash\big(\mathbf{K}^\top\mathbf{u}(\boldsymbol{\beta})\big),
\end{equation}
so that $\boldsymbol{\alpha}(\boldsymbol{\beta})=-\gamma\log\mathbf{v}(\boldsymbol{\beta})$.
Define
\begin{equation*}
F(\boldsymbol{\beta}) := f(\boldsymbol{\alpha}(\boldsymbol{\beta}),\boldsymbol{\beta}),
\qquad
\Phi(\boldsymbol{\beta}) := F(\boldsymbol{\beta}) + \iota_{+}(\boldsymbol{\beta}).
\end{equation*}
The reduced objective $F$ is convex and continuously differentiable since it admits a log-sum-exp form in $\boldsymbol{\beta}$.
By Danskin's theorem~\citep{bertsekas1999nonlinear,rockafellar1998variational}, the gradient satisfies
\begin{equation*}
\nabla F(\boldsymbol{\beta})
=
\nabla_{\boldsymbol{\beta}} f(\boldsymbol{\alpha}(\boldsymbol{\beta}),\boldsymbol{\beta})
=
\boldsymbol{\zeta}-\mathbf{u}\odot(\mathbf{K}\mathbf{v}),
\end{equation*}
where $\mathbf{u}=\exp(-\boldsymbol{\beta}/\gamma)$ and $\mathbf{v}=\nu\oslash(\mathbf{K}^\top \mathbf{u})$.

\paragraph{Accelerated Proximal Gradient.}
We minimize $\Phi$ using FISTA~\citep{beck2009fast}.
At the extrapolated point $\boldsymbol{\xi}^{(k)}$, we first evaluate the exact reduced gradient using
\begin{equation*}
\mathbf{u}_{\xi}^{(k)}=\exp(-\boldsymbol{\xi}^{(k)}/\gamma),
\qquad
\mathbf{v}_{\xi}^{(k)}=\nu\oslash\big(\mathbf{K}^\top\mathbf{u}_{\xi}^{(k)}\big).
\end{equation*}
The proximal-gradient update is
\begin{equation}
\label{eq:beta_update}
\boldsymbol{\beta}^{(k+1)}
=
\Big[
\boldsymbol{\xi}^{(k)}
-\eta\big(
\boldsymbol{\zeta}
-\mathbf{u}_{\xi}^{(k)}\odot(\mathbf{K}\mathbf{v}_{\xi}^{(k)})
\big)
\Big]_+
=
\Big[\boldsymbol{\xi}^{(k)}-\eta\nabla F(\boldsymbol{\xi}^{(k)})\Big]_+,
\end{equation}
where $\eta$ is the step size and $[\cdot]_+$ denotes projection onto $\mathbb{R}^n_{\ge 0}$.
The extrapolation step is
\begin{equation}
\label{eq:extrapolation}
\boldsymbol{\xi}^{(k+1)}
=
\boldsymbol{\beta}^{(k+1)}
+\frac{t_k-1}{t_{k+1}}\big(\boldsymbol{\beta}^{(k+1)}-\boldsymbol{\beta}^{(k)}\big),
\qquad
t_{k+1}=\frac{1+\sqrt{1+4t_k^2}}{2}.
\end{equation}

\begin{lemma}[Strong Duality]
\label{lem:strong_duality}
Assume $\gamma>0$, $\nu\succ \mathbf{0}$, $\mu\succ \mathbf{0}$, and $c>1$ so that $\boldsymbol{\zeta}=c\mu$.
Then the entropic SROT problem satisfies strong duality, and there exists a dual optimal pair
$(\boldsymbol{\alpha}^\star,\boldsymbol{\beta}^\star)$.
\end{lemma}

\begin{proof}
Consider $\mathbf{P}^0:=\mu\nu^\top$. Then $\mathbf{P}^0\succ \mathbf{0}$,
\[
(\mathbf{P}^0)^\top\mathbf{1}_n
=
\nu(\mu^\top\mathbf{1}_n)
=
\nu,
\qquad
\mathbf{P}^0\mathbf{1}_m
=
\mu(\nu^\top\mathbf{1}_m)
=
\mu
\prec
c\mu
=
\boldsymbol{\zeta}.
\]
Thus Slater's condition holds for the inequality constraint $\mathbf{P}\mathbf{1}_m\le \boldsymbol{\zeta}$.
Strong duality follows.
\end{proof}

\begin{lemma}[Lipschitz Smoothness of $\nabla F$]
\label{lem:lipschitz}
Let $\gamma>0$ and $\mathbf{K}=\exp(-\mathbf{C}/\gamma)$. The gradient $\nabla F$ is Lipschitz continuous on $\mathbb{R}^n$.
In particular, the following is a valid global Lipschitz constant:
\begin{equation}
\label{eq:lipschitz_const}
\overline{L} := \frac{1}{2\gamma}.
\end{equation}
\end{lemma}

\begin{proof}
The Hessian of $F$ admits the form
\begin{equation}
\label{eq:hessian_F}
\nabla^2 F(\boldsymbol{\beta})
=
\frac{1}{\gamma}
\sum_{j=1}^m \nu_j
\Big(
\mathrm{Diag}(\mathbf{p}_{\cdot|j})
-
\mathbf{p}_{\cdot|j}\mathbf{p}_{\cdot|j}^\top
\Big),
\end{equation}
where $\mathbf{p}_{\cdot|j}\in\Delta_n$ is a column-wise probability vector induced by $\mathbf{K}$ and $\boldsymbol{\beta}$.
For any $\mathbf{p}\in\Delta_n$, define
\[
\mathbf{M}(\mathbf{p})
:=
\mathrm{Diag}(\mathbf{p})-\mathbf{p}\mathbf{p}^\top.
\]
The diagonal entries satisfy $M_{ii}=p_i(1-p_i)$ and the off-diagonal entries satisfy $M_{ik}=-p_ip_k$ for $i\neq k$.
For each row $i$, the sum of absolute off-diagonal entries is
\[
\sum_{k\neq i}|M_{ik}|
=
\sum_{k\neq i}p_ip_k
=
p_i(1-p_i).
\]
By Gershgorin's circle theorem~\citep{horn2012matrix}, every eigenvalue $\lambda$ of $\mathbf{M}(\mathbf{p})$ lies in some interval
\[
|\lambda - p_i(1-p_i)| \le p_i(1-p_i),
\]
hence $0\le \lambda \le 2p_i(1-p_i)\le 1/2$.
Therefore $\|\mathbf{M}(\mathbf{p})\|_2 \le 1/2$ and \eqref{eq:hessian_F} implies
\[
\|\nabla^2 F(\boldsymbol{\beta})\|_2
\le
\frac{1}{\gamma}\sum_{j=1}^m \nu_j\cdot \frac{1}{2}
=
\frac{1}{2\gamma}.
\]
This yields \eqref{eq:lipschitz_const}.
\end{proof}

\begin{theorem}[Dual Convergence and Rate]
\label{thm:dual_fista_rate}
Let $0<\eta\le 1/\overline{L}$, where $\overline{L}$ is defined in \eqref{eq:lipschitz_const}.
Then the iterates $\{\boldsymbol{\beta}^{(k)}\}$ produced by \eqref{eq:beta_update}--\eqref{eq:extrapolation}
satisfy
\begin{equation}
\label{eq:fista_rate}
\Phi(\boldsymbol{\beta}^{(k)})-\Phi^\star
\le
\frac{2\|\boldsymbol{\beta}^{(0)}-\boldsymbol{\beta}^\star\|_2^2}{\eta(k+1)^2},
\end{equation}
where $\Phi^\star=\min_{\boldsymbol{\beta}}\Phi(\boldsymbol{\beta})$ and $\boldsymbol{\beta}^\star$ is any minimizer of $\Phi$.
In particular, $\Phi(\boldsymbol{\beta}^{(k)})\to \Phi^\star$ with rate $\mathcal{O}(1/k^2)$.
\end{theorem}

\begin{proof}
By construction, \eqref{eq:alpha_update} gives the exact minimizer $\boldsymbol{\alpha}(\boldsymbol{\xi}^{(k)})$ at the extrapolated point through $\mathbf{u}_{\xi}^{(k)}$ and $\mathbf{v}_{\xi}^{(k)}$.
Thus \eqref{eq:beta_update} is the proximal-gradient step applied to $\Phi$ with the exact gradient $\nabla F(\boldsymbol{\xi}^{(k)})$.
Since $F$ is convex and $\nabla F$ is $\overline{L}$-Lipschitz, the standard FISTA guarantee applies and yields \eqref{eq:fista_rate}
\citep{beck2009fast,beck2017first}.
The choice $\eta=\gamma$ in the main-paper algorithm is valid because $\gamma\le 1/\overline{L}=2\gamma$.
\end{proof}

\begin{theorem}[Convergence to the Optimal Solution of Entropic SROT]
\label{thm:primal_optimal_convergence}
Assume $\gamma>0$, $\nu\succ \mathbf{0}$, $\mu\succ \mathbf{0}$, and $c>1$ so that $\boldsymbol{\zeta}=c\mu$.
Let $\{\boldsymbol{\beta}^{(k)}\}$ be generated by \eqref{eq:beta_update}--\eqref{eq:extrapolation} with $0<\eta\le 1/\overline{L}$,
and define the associated primal plans
\begin{equation}
\label{eq:primal_from_dual}
\mathbf{P}^{(k)}
:=
\widetilde{\mathbf{P}}\big(\boldsymbol{\alpha}(\boldsymbol{\beta}^{(k)}),\boldsymbol{\beta}^{(k)}\big)
=
\mathbf{D}(\mathbf{u}^{(k)})\,\mathbf{K}\,\mathbf{D}(\mathbf{v}^{(k)}),
\end{equation}
with
\begin{equation}
\label{eq:uv_k}
\mathbf{u}^{(k)}=\exp(-\boldsymbol{\beta}^{(k)}/\gamma),
\qquad
\mathbf{v}^{(k)}=\nu\oslash(\mathbf{K}^\top \mathbf{u}^{(k)}).
\end{equation}
Then $\mathbf{P}^{(k)}$ converges to the unique optimal transport plan $\mathbf{P}^\star$ of the entropic SROT problem.
\end{theorem}

\begin{proof}
The primal objective of the entropic SROT problem is strictly convex due to the entropic term, hence it admits a unique minimizer $\mathbf{P}^\star$.
By Lemma~\ref{lem:strong_duality}, strong duality holds and there exists a dual optimal pair
$(\boldsymbol{\alpha}^\star,\boldsymbol{\beta}^\star)$ satisfying the KKT conditions.
Moreover, the optimal primal plan admits the scaling form
\[
\mathbf{P}^\star
=
\widetilde{\mathbf{P}}(\boldsymbol{\alpha}^\star,\boldsymbol{\beta}^\star)
=
\mathbf{D}(\exp(-\boldsymbol{\beta}^\star/\gamma))\,\mathbf{K}\,\mathbf{D}(\exp(-\boldsymbol{\alpha}^\star/\gamma)).
\]

By Theorem~\ref{thm:dual_fista_rate}, $\Phi(\boldsymbol{\beta}^{(k)})\to\Phi^\star$.
Moreover, $F$ is coercive on $\mathbb{R}^n_{\ge 0}$ under $c>1$, $\mu\succ\mathbf{0}$, and $K_{ij}>0$ for all $i,j$.
Indeed, writing $\boldsymbol{\beta}=s\mathbf{1}_n+\mathbf{r}$ with $s=\min_i\beta_i$, $\mathbf{r}\ge 0$, and $\min_i r_i=0$, the log-sum-exp part decreases by $s$ while
$\langle\boldsymbol{\beta},\boldsymbol{\zeta}\rangle=cs+c\langle\mathbf{r},\mu\rangle$; the remaining log-sum-exp term is bounded below because every entry of $\mathbf{K}$ is positive.
Hence the iterates lie in a bounded sublevel set and admit cluster points.
For convex composite minimization, any cluster point of $\{\boldsymbol{\beta}^{(k)}\}$ is a minimizer of $\Phi$
\citep{beck2017first}.
Let $\bar{\boldsymbol{\beta}}$ be such a cluster point.
The mapping $\boldsymbol{\beta}\mapsto \mathbf{P}(\boldsymbol{\beta})$ defined by \eqref{eq:primal_from_dual}--\eqref{eq:uv_k} is continuous,
hence along a convergent subsequence, $\mathbf{P}^{(k)}\to \mathbf{P}(\bar{\boldsymbol{\beta}})$.
Since $\bar{\boldsymbol{\beta}}$ is dual-optimal and strong duality holds, $\mathbf{P}(\bar{\boldsymbol{\beta}})$ is primal-optimal.
By uniqueness of the primal optimum, $\mathbf{P}(\bar{\boldsymbol{\beta}})=\mathbf{P}^\star$.
Therefore all cluster points of $\{\mathbf{P}^{(k)}\}$ coincide with $\mathbf{P}^\star$, which implies $\mathbf{P}^{(k)}\to \mathbf{P}^\star$.
\end{proof}

\paragraph{Convergence.}
Theorem~\ref{thm:dual_fista_rate} establishes an $\mathcal{O}(1/k^2)$ rate for the dual objective suboptimality.
Theorem~\ref{thm:primal_optimal_convergence} further guarantees convergence to the unique optimal transport plan of the entropic SROT problem.

\subsection{Outer-Loop Convergence to the Unregularized SROT Optimum}
This section discusses how repeatedly solving entropically regularized SROT problems with a modified cost matrix yields convergence to the optimum of the original SROT problem.
\label{app:outer_loop}
\paragraph{Basic properties.}
The set $\mathcal{U}:=\{\mathbf{P}\ge 0:\mathbf{P}^\top\mathbf{1}_n=\nu,\ \mathbf{P}\mathbf{1}_m\le\boldsymbol{\zeta}\}$ is a nonempty closed convex polytope.
In particular, if $\nu\succ\mathbf{0}$, $\mu\succ\mathbf{0}$ and $c>1$, then $\mathbf{P}^0=\mu\nu^\top$ is strictly feasible for the inequality constraint, which implies Slater's condition and strong duality.

\begin{proposition}[Outer-loop convergence to unregularized SROT]
\label{prop:outer_loop_conv}
Assume $\gamma>0$, $\nu\succ\mathbf{0}$, $\mu\succ\mathbf{0}$, and $c>1$, and initialize $\mathbf{P}^{(0)}=\mu\nu^\top$.
Let $\{\mathbf{P}^{(\ell)}\}_{\ell\ge 0}\subset\mathcal{U}$ be generated by the Bregman proximal-point updates in the main paper, where each entropic subproblem is evaluated at its optimizer, equivalently at the limit point of the inner solver in Theorem~\ref{thm:primal_optimal_convergence}.
Then the sequence $\{\mathbf{P}^{(\ell)}\}$ converges to an optimal solution of the unregularized SROT problem as $\ell\to\infty$.
\end{proposition}

\begin{proof}
The update is the Bregman proximal-point method on the convex objective
$\langle \mathbf{C},\cdot\rangle$ over the closed convex set $\mathcal{U}$, with the KL divergence as the Bregman distance.
In particular, \citet{xie2020fast} shows that the iterates generated by the corresponding Bregman proximal-point updates converge to an optimal solution of the original unregularized SROT as $\ell\to\infty$.
Since SROT differs only in the choice of a closed convex feasible set $\mathcal{U}$ (equality constraint on the target marginal and inequality capacity constraint on the source marginal),
the same proximal-point argument applies, yielding convergence to an optimal solution of the unregularized SROT problem.
\end{proof}
\subsection[Convex Relaxation and Rounding]{Convex Relaxation and Rounding: Connecting SROT to the NP-hard $k$-Subset Optimum}
\label{sec:convex_relax_round}
This section quantifies how far the subset selected by SROT can be from the optimal $k$-subset and presents a regret bound.
\paragraph{The optimal $k$-subset OT objective.}
Fix the target distribution $\nu\in\Delta_m$ and the ground-cost matrix $\mathbf{C}\in\mathbb{R}^{n\times m}$.
For any subset $S\subset[n]$ with $|S|=k$, define the uniform $k$-subset distribution
\[
\mu_S \;:=\; \frac{1}{k}\,\mathbf{1}_S \in \Delta_n,
\]
where $(\mathbf{1}_S)_i=1$ if $i\in S$ and $0$ otherwise.
The ideal selection problem is
\begin{equation}
\label{eq:k_subset_ot}
\mathsf{OPT}_{k}
\;:=\;
\min_{S\subset[n],\,|S|=k}\ \mathcal{W}(\mu_S,\nu),
\end{equation}
where $\mathcal{W}(\cdot,\cdot)$ is the balanced OT cost.
Optimizing \eqref{eq:k_subset_ot} is NP-hard in general because, when source candidates and targets coincide, it contains the equal-size $k$-median problem as a special case~\citep{bandyapadhyay2023lossy}.
Thus, one should not expect a polynomial-time algorithm that exactly recovers an optimal subset
$S^\star\in\arg\min_{|S|=k}\mathcal{W}(\mu_S,\nu)$.

\paragraph{SROT as a convex relaxation of the $k$-subset constraint.}
Under the SROT formulation in the main paper, the source marginal is not fixed to a discrete $\mu_S$.
Instead, it is optimized as a fractional weight vector $\mathbf{w}\in\Delta_n$ under a capacity cap
$\mathbf{w}\le c\,\mu$.
In the uniform-prior regime $\mu=\frac{1}{n}\mathbf{1}_n$, this becomes
\[
0 \le w_i \le \frac{c}{n}\qquad \forall i\in[n].
\]
Let $\mathsf{OPT}_{\mathrm{SROT}}$ denote the optimal SROT objective value $\langle \mathbf{C},\mathbf{P}^\star\rangle$.
If we write $\mathbf{w}^\star:=\mathbf{P}^\star\mathbf{1}_m$, then
\begin{equation}
\label{eq:srot_as_min_over_w}
\mathsf{OPT}_{\mathrm{SROT}}
\;=\;
\min_{\substack{\mathbf{w}\in\Delta_n\\ \mathbf{w}\le c\,\mu}}\ \mathcal{W}(\mathbf{w},\nu),
\end{equation}
since for a fixed feasible $\mathbf{w}$ the cheapest way to match $(\mathbf{w},\nu)$ is exactly $\mathcal{W}(\mathbf{w},\nu)$.

\paragraph{When the relaxation is a lower bound for the $k$-subset optimum.}
A key calibration aligns the cap with uniform $k$-subset weights by setting $c=n/k$ so that $w_i\le 1/k$.
Then every $\mu_S$ with $|S|=k$ is feasible for \eqref{eq:srot_as_min_over_w}, hence SROT relaxes \eqref{eq:k_subset_ot}.

\begin{proposition}[Relaxation lower bound]
\label{prop:relax_lower_bound}
Assume $\mu=\frac{1}{n}\mathbf{1}_n$ and choose $c=n/k$.
Then
\[
\mathsf{OPT}_{\mathrm{SROT}}\ \le\ \mathsf{OPT}_{k}.
\]
\end{proposition}

\paragraph{Exactness: when SROT and the $k$-subset optimum coincide.}
Under $c=n/k$, the feasible polytope $\{\mathbf{w}\in\Delta_n:\ 0\le w_i\le 1/k\}$ has extreme points that are exactly
the uniform $k$-subset distributions $\{\mu_S:\ |S|=k\}$.
Hence, whenever an SROT optimizer $\mathbf{w}^\star$ is an extreme point, the relaxation is tight and it encodes a globally optimal $k$-subset for \eqref{eq:k_subset_ot}.
In this case, the $k$ indices with nonzero mass are the $k$ largest weights, and Top-$k$ rounding is lossless.

\paragraph{Rounding SROT: from $\mathbf{w}^\star$ to an explicit $k$-subset.}
SROT produces a hard subset via
\[
\mathcal{S}_{\mathrm{sel}}:=\mathrm{TopK}(\mathbf{w}^\star,k),
\qquad
\mu_{\mathrm{sel}}:=\mu_{\mathcal{S}_{\mathrm{sel}}}.
\]
This yields a computable a posteriori certificate
\begin{equation}
\label{eq:sandwich}
\mathsf{OPT}_{\mathrm{SROT}}
\ \le\
\mathsf{OPT}_{k}
\ \le\
\mathcal{W}(\mu_{\mathrm{sel}},\nu),
\end{equation}
where the rightmost term is obtained by computing the balanced OT cost on the selected subset.

\paragraph{A gap bound in OT cost: rounded subset versus the NP-hard optimum.}
To quantify how far $\mu_{\mathrm{sel}}$ can be from the unknown optimal subset distribution, we use a stability bound with respect to the source marginal.
Assume that the cost matrix is bounded as $0\le C_{ij}\le C_{\max}$ for all $(i,j)$.

\begin{lemma}[Lipschitz stability in the source marginal~\citep{peyre2019computational}]
\label{lem:rounding_stability}
For any $a,b\in\Delta_n$,
\[
\mathcal{W}(a,\nu)\ \le\ \mathcal{W}(b,\nu)\ +\ \frac{C_{\max}}{2}\,\|a-b\|_1.
\]
In particular,
\begin{equation}
\label{eq:lip_ot}
\mathcal{W}(\mu_{\mathrm{sel}},\nu)\ \le\ \mathcal{W}(\mathbf{w}^\star,\nu)\ +\ \frac{C_{\max}}{2}\,\|\mu_{\mathrm{sel}}-\mathbf{w}^\star\|_1.
\end{equation}
\end{lemma}

\paragraph{Top-$k$ rounding loss is controlled by the tail mass.}
Define the top-$k$ tail mass of $\mathbf{w}^\star$ as
\[
\delta_k \;:=\; 1-\sum_{i\in \mathcal{S}_{\mathrm{sel}}} w_i^\star.
\]
If $c=n/k$, then $w_i^\star\le 1/k$ for all $i$, and the following identity holds
\begin{equation}
\label{eq:l1_identity}
\|\mu_{\mathrm{sel}}-\mathbf{w}^\star\|_1 \;=\; 2\delta_k.
\end{equation}
Moreover, $\mathcal{W}(\mathbf{w}^\star,\nu)=\mathsf{OPT}_{\mathrm{SROT}}$.
Indeed, $\mathbf{P}^\star$ is feasible for the balanced OT with marginals $(\mathbf{w}^\star,\nu)$, and any cheaper coupling would also be feasible for SROT, contradicting optimality of $\mathbf{P}^\star$.
Combining \eqref{eq:lip_ot} and \eqref{eq:l1_identity} yields
\begin{equation*}
\mathcal{W}(\mu_{\mathrm{sel}},\nu)-\mathsf{OPT}_{\mathrm{SROT}}
\ \le\
C_{\max}\,\delta_k.
\end{equation*}

\begin{theorem}[Regret bound versus the NP-hard $k$-subset optimum]
\label{thm:regret_bound}
Assume $\mu=\frac{1}{n}\mathbf{1}_n$ and choose $c=n/k$.
If $0\le C_{ij}\le C_{\max}$, then for $\mathcal{S}_{\mathrm{sel}}=\mathrm{TopK}(\mathbf{w}^\star,k)$ and $\mu_{\mathrm{sel}}=\mu_{\mathcal{S}_{\mathrm{sel}}}$,
\begin{equation*}
0\ \le\ \mathcal{W}(\mu_{\mathrm{sel}},\nu)-\mathsf{OPT}_{k}
\ \le\
\mathcal{W}(\mu_{\mathrm{sel}},\nu)-\mathsf{OPT}_{\mathrm{SROT}}
\ \le\
C_{\max}\,\delta_k.
\end{equation*}
\end{theorem}

\paragraph{Interpretation.}
Theorem~\ref{thm:regret_bound} isolates a single instance-dependent quantity $\delta_k$.
If SROT concentrates nearly all mass on its top-$k$ entries, then $\delta_k$ is small and Top-$k$ rounding is provably near-optimal for \eqref{eq:k_subset_ot}.
Moreover, the sandwich bound \eqref{eq:sandwich} provides a direct instance-wise certificate of suboptimality.

{\color{black}
\paragraph{Empirical residual mass.}
We measure the discarded transport mass $\delta_k$ under the main experimental settings with a 5\% selection budget. As shown in Table~\ref{tab:residual_mass}, $\delta_k$ ranges from 0.0399 to 0.0807, indicating that the selected Top-$k$ samples retain approximately 91.9\%--96.0\% of the transport mass. These results provide empirical support for the rounding step.
\par}

\begin{table}[htbp]
    \centering
    \color{black}
    \captionsetup{labelfont={color=black}}
    \begin{tabular}{lccc}
        \toprule
        Model & BBH & MMLU & TyDiQA \\
        \midrule
        Llama-3-8B & 0.0706 & 0.0625 & 0.0399 \\
        Qwen2.5-7B & 0.0680 & 0.0807 & 0.0433 \\
        \bottomrule
    \end{tabular}
    \caption{\textcolor{black}{Residual transport mass $\delta_k$ after Top-$k$ selection under the main experimental settings. Lower values indicate greater retention of transport mass.}}
    \label{tab:residual_mass}
\end{table}

\paragraph{Fixing $c$ first and choosing $k$ afterwards.}
In practice, one may fix $c$ to solve SROT and obtain $\mathbf{w}^\star$, and only then decide a hard subset budget $k$.
A clean comparison to $\mathsf{OPT}_k$ via Proposition~\ref{prop:relax_lower_bound} requires that every $\mu_S$ with $|S|=k$ is feasible for SROT, which holds when $1/k \le c/n$.
For general $(c,k)$, Lemma~\ref{lem:rounding_stability} gives
\[
\mathcal{W}(\mu_{\mathrm{sel}},\nu)
\ \le\
\mathsf{OPT}_{\mathrm{SROT}}
\ +\ \frac{C_{\max}}{2}\,\|\mu_{\mathrm{sel}}-\mathbf{w}^\star\|_1,
\]
and the $\ell_1$ term admits the upper bound
\[
\|\mu_{\mathrm{sel}}-\mathbf{w}^\star\|_1
\ \le\
2\delta_k\ +\ 2\sum_{i\in\mathcal{S}_{\mathrm{sel}}}\bigl(w_i^\star-1/k\bigr)_+
\ \le\
2\delta_k\ +\ 2k\Bigl(\frac{c}{n}-\frac{1}{k}\Bigr)_+,
\]
using $w_i^\star\le c/n$.
This makes explicit how the choice of $k$ interacts with the SROT-induced sparsity scale, and the sharpest bound emerges when $k=n/c$.

\subsection{Proof of the Target-Risk Bound}
\label{app:target_risk_proof}
\begin{proof}[Proof of the target-risk bound]
Let
\[
\mathbf{g}_\nu := \mathbb{E}_{\tilde z\sim\nu}[g_\theta(\tilde z)]
=\nabla\varepsilon_\nu(\theta),
\qquad
\mathbf{g}_S := \mathbb{E}_{z\sim\mu_S}[g_\theta(z)].
\]
By $L$-smoothness of $\varepsilon_\nu$, for $\theta'=\theta-\eta\mathbf{g}_S$,
\[
\varepsilon_\nu(\theta')
\le
\varepsilon_\nu(\theta)
-\eta\langle \mathbf{g}_\nu,\mathbf{g}_S\rangle
+
\frac{L\eta^2}{2}\|\mathbf{g}_S\|_2^2.
\]
Since $\eta\le 1/L$,
\[
\varepsilon_\nu(\theta')
\le
\varepsilon_\nu(\theta)
-\eta\langle \mathbf{g}_\nu,\mathbf{g}_S\rangle
+
\frac{\eta}{2}\|\mathbf{g}_S\|_2^2
=
\varepsilon_\nu(\theta)
-\frac{\eta}{2}\|\mathbf{g}_\nu\|_2^2
+\frac{\eta}{2}\|\mathbf{g}_S-\mathbf{g}_\nu\|_2^2.
\]
For any coupling $\pi\in\Pi(\mu_S,\nu)$ between selected source and target examples,
Jensen's inequality gives
\[
\|\mathbf{g}_S-\mathbf{g}_\nu\|_2^2
=
\left\|\mathbb{E}_{(z,\tilde z)\sim\pi}
\left[g_\theta(z)-g_\theta(\tilde z)\right]\right\|_2^2
\le
\mathbb{E}_{(z,\tilde z)\sim\pi}
\left\|g_\theta(z)-g_\theta(\tilde z)\right\|_2^2.
\]
Taking the infimum over $\pi$ yields
$\|\mathbf{g}_S-\mathbf{g}_\nu\|_2^2\le W_{2,\theta}^2(\mu_S,\nu)$.
Substituting this into the previous inequality proves the target-risk bound stated in the main paper.
\end{proof}

\section{Optimization Dynamics of SROT}
\label{app:optimization_dynamics}

\begin{figure}[H]
    \centering
    \includegraphics[width=0.62\linewidth]{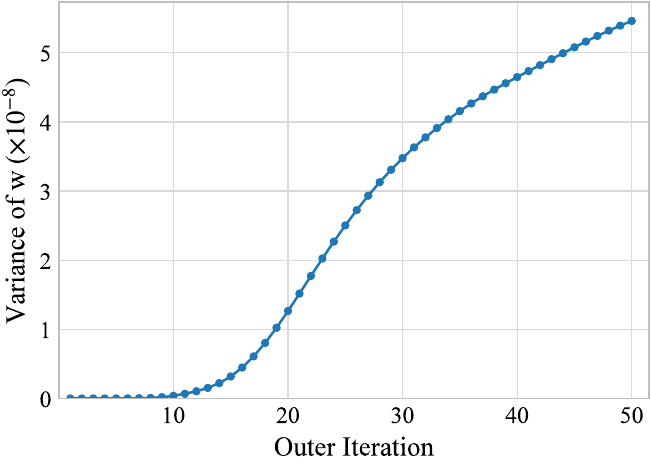}
    \caption{Evolution of the variance of source marginal weights $\mathbf{w}$ during SROT optimization. The increasing variance indicates that the algorithm progressively concentrates mass on fewer, more relevant samples, thereby inducing sparsity.}
    \label{fig:variance}
\end{figure}

To understand how the SROT solver identifies the core subset, we analyze the evolution of the source marginal distribution $\mathbf{w}$ during the Bregman proximal-point iterations.
Specifically, we track the variance of the entries in $\mathbf{w}$ across the outer loop iterations.
We empirically observe a consistent increasing trend in variance across our experiments. Figure~\ref{fig:variance} provides a representative illustration of this optimization trajectory.

This phenomenon confirms the effectiveness of our semi-relaxed formulation:
Initially, the entropy regularization encourages a dense coupling, resulting in a low-variance, near-uniform $\mathbf{w}$.
As the outer loop progresses, the mass concentrates on a smaller set of high-utility samples, increasing the variance of $\mathbf{w}$ and effectively inducing sparsity.

\section{Additional Experimental Details}
\label{app:exp_details}

\subsection{Instruction Tuning Hyperparameters}
\label{app:hyperparams}

Table~\ref{tab:it_hparams} lists the hyperparameters used for instruction tuning across all methods unless otherwise specified. Table~\ref{tab:srot_hparams} reports the SROT hyperparameters for data selection.

\begin{table}[htbp]
    \centering
    \begin{tabular}{l r}
        \toprule
        Hyperparameter & Value \\
        \midrule
        Learning rate  & $2 \times 10^{-5}$ \\
        Optimizer      & Adam \\
        LoRA rank      & 128 \\
        LoRA $\alpha$  & 512 \\
        Dropout        & 0.1 \\
        Checkpoints    & 2 \\
        Projection dimension & 8192 \\
        \bottomrule
    \end{tabular}
    \caption{Training hyperparameters for instruction tuning.}
    \label{tab:it_hparams}
\end{table}

\begin{table}[htbp]
    \centering
    \begin{tabular}{l r}
        \toprule
        Hyperparameter & Value \\
        \midrule
        Entropic regularization strength $\gamma$ & 0.05 \\
        Outer iterations $L_{\text{out}}$         & 50 \\
        Inner iterations $L_{\text{in}}$          & 25 \\
        Wasserstein distance order $q$            & 2 \\
        \bottomrule
    \end{tabular}
    \caption{SROT hyperparameters for data selection.}
    \label{tab:srot_hparams}
\end{table}

\subsection{Datasets and Evaluation Protocol}
\label{app:datasets}

We evaluate on three target benchmarks that cover multiple-choice questions (MMLU), span extraction (TyDiQA), and chain-of-thought style reasoning (BBH).
Table~\ref{tab:eval_stats} reports the few-shot evaluation protocol and the sizes of the validation and test splits.
\textcolor{black}{For BBH, we use 69 validation examples and 27 test examples in the main-text experiments. Additional results evaluated on 1,080 test examples with the same validation set are reported in Table~\ref{tab:bbh_full_test}.}

\begin{table}[htbp]
    \centering
    \begin{tabular}{l c c r l}
        \toprule
        Dataset & \#Shots & $|D_{\text{val}}|$ & $|D_{\text{test}}|$ & Answer Type \\
        \midrule
        MMLU   & 5  & 285 & 18{,}721 & Letter options \\
        TyDiQA & 1  & 9   & 1{,}713  & Span \\
        BBH    & 3 & 69 & \textcolor{black}{27} & CoT and answer \\
        \bottomrule
    \end{tabular}
    \caption{Statistics of evaluation datasets and few-shot protocols.}
    \label{tab:eval_stats}
\end{table}

\paragraph{Instruction-tuning source pool.}
Following prior work, we construct the source training pool using four instruction datasets.
Table~\ref{tab:source_pool_stats} summarizes dataset statistics.

\begin{table}[htbp]
    \centering
    \begin{tabular}{l r l}
        \toprule
        Dataset & \#Instances & Sourced from \\
        \midrule
        FLAN V2          & 100{,}000 & NLP datasets and human-written instructions \\
        CoT             & 100{,}000 & NLP datasets and human-written CoTs         \\
        Dolly           & 15{,}011  & Human-written from scratch                  \\
        OpenAssistant 1 & 55{,}668  & Human-written from scratch                  \\
        \bottomrule
    \end{tabular}
    \caption{Details of the instruction-tuning source pool.}
    \label{tab:source_pool_stats}
    
\end{table}

\paragraph{Evaluation metrics.}
For BBH and MMLU, we report accuracy.
For TyDiQA, we report token-level F1 score and Exact Match following the standard evaluation protocol~\citep{clark2020tydi}.
Given a predicted answer $\hat{a}$ and a reference answer $a$, let $\mathrm{Prec} = \frac{|\hat{a}\cap a|}{|\hat{a}|}$ and $\mathrm{Rec} = \frac{|\hat{a}\cap a|}{|a|}$ denote token-level precision and recall after normalization.
We compute
\[
\mathrm{F1}(\hat{a}, a)=\frac{2\,\mathrm{Prec}\cdot \mathrm{Rec}}{\mathrm{Prec}+\mathrm{Rec}}.
\]
EM is defined as $\mathbb{I}[\hat{a}=a]$ after normalization, and the final scores are averaged over examples.

\subsection{Runs, Seeds, and Statistical Significance}
\label{app:variance}

\begin{hlblock}
Given the warm-up model, data selection is deterministic for all methods except Random, whose seed additionally controls the sampled subset. To account for fine-tuning stochasticity, every reported number in the paper is the mean over three independent fine-tuning runs with different training seeds; the seed controls LoRA initialization, data-order shuffling, and dropout. Table~\ref{tab:main_results_std} restates the main results together with the standard deviation over the three runs; additional analysis tables report 3-seed means. As a scale-free endpoint-level summary, we apply an exact one-sided sign test to each comparison over the eight main-result endpoints (2 models $\times$ 4 metrics). SROT is higher on all eight endpoints against Random, LESS, and TAROT, yielding $p{=}0.0039$ for each comparison. Because these endpoints share models and tasks and are not independent experimental replications, we treat this result as descriptive omnibus evidence rather than a per-task significance claim.
\end{hlblock}

\begin{hlblock}
All experiments are conducted on NVIDIA H100 GPUs (80\,GB) with 96\,GB host memory per job under Rocky Linux 9; we use PyTorch~2.x with CUDA~12, Hugging Face \texttt{transformers} and \texttt{peft} (LoRA), and \texttt{open-instruct} for evaluation.
\end{hlblock}

\begin{table}[htbp]
    \centering
    \small
    \begin{tabular}{l c c c c}
        \toprule
        Method & BBH & MMLU & TyDiQA F1 & TyDiQA EM \\
        \midrule
        \multicolumn{5}{c}{\textbf{Llama-3-8B}} \\
        \midrule
        Random & \hlnew{0.6173\,$\pm$\,0.0214} & \hlnew{0.6515\,$\pm$\,0.0013} & \hlnew{67.46\,$\pm$\,1.32} & \hlnew{49.91\,$\pm$\,1.47} \\
        LESS & \hlnew{0.6296\,$\pm$\,0.0370} & \hlnew{0.6516\,$\pm$\,0.0026} & \hlnew{69.58\,$\pm$\,2.29} & \hlnew{53.84\,$\pm$\,2.36} \\
        TAROT & \hlnew{0.6420\,$\pm$\,0.0214} & \hlnew{0.6541\,$\pm$\,0.0005} & \hlnew{70.48\,$\pm$\,1.34} & \hlnew{53.23\,$\pm$\,0.87} \\
        \textbf{SROT} & \hlnew{\textbf{0.6667}\,$\pm$\,0.0370} & \hlnew{\textbf{0.6543}\,$\pm$\,0.0011} & \hlnew{\textbf{71.31}\,$\pm$\,0.87} & \hlnew{\textbf{54.65}\,$\pm$\,1.41} \\
        \midrule
        \multicolumn{5}{c}{\textbf{Qwen2.5-7B}} \\
        \midrule
        Random & \hlnew{0.6543\,$\pm$\,0.0214} & \hlnew{0.7411\,$\pm$\,0.0003} & \hlnew{70.41\,$\pm$\,0.75} & \hlnew{53.92\,$\pm$\,1.32} \\
        LESS & \hlnew{0.6667\,$\pm$\,0.0000} & \hlnew{0.7412\,$\pm$\,0.0010} & \hlnew{71.52\,$\pm$\,1.32} & \hlnew{54.60\,$\pm$\,1.53} \\
        TAROT & \hlnew{0.6543\,$\pm$\,0.0214} & \hlnew{0.7421\,$\pm$\,0.0008} & \hlnew{71.35\,$\pm$\,1.53} & \hlnew{53.94\,$\pm$\,2.93} \\
        \textbf{SROT} & \hlnew{\textbf{0.6790}\,$\pm$\,0.0214} & \hlnew{\textbf{0.7428}\,$\pm$\,0.0006} & \hlnew{\textbf{72.31}\,$\pm$\,1.23} & \hlnew{\textbf{55.83}\,$\pm$\,1.60} \\
        \bottomrule
    \end{tabular}
    \caption{\hlnewtext{Main results with 3-seed standard deviations (mean\,$\pm$\,std). Same setting as the main-results table in the main paper.}}
    \label{tab:main_results_std}
\end{table}

\section{Additional Experiments}

\subsection{Diversity Across Feature Spaces}
\label{app:diversity_spaces}

\begin{figure}[t]
    \centering
    \begin{subfigure}[t]{0.45\textwidth}
        \centering
        \includegraphics[width=\linewidth]{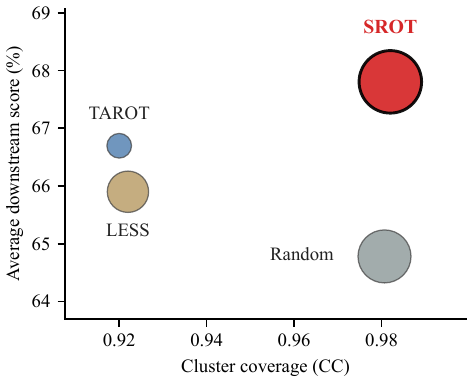}
        \caption{Neutral text space}
        \label{fig:teaser_neutral}
    \end{subfigure}
    \hfill
    \begin{subfigure}[t]{0.45\textwidth}
        \centering
        \includegraphics[width=\linewidth]{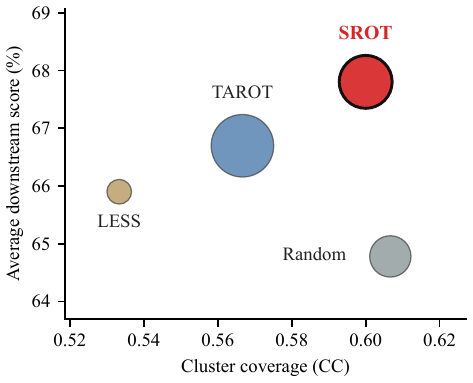}
        \caption{\hlsixt{Gradient space (no whitening)}}
        \label{fig:teaser_gradnowhiten}
    \end{subfigure}
    \caption{\hlsixt{Accuracy--diversity Pareto view of data-selection methods on Llama-3-8B (averaged over BBH/MMLU/TyDiQA), in the neutral text space and the unwhitened gradient space; the whitened gradient space is shown in the main-text teaser. Bubble size = within-panel rank of inverse redundancy (larger = lower APS). SROT attains the highest accuracy in both spaces while remaining among the least redundant; in the unwhitened space TAROT is comparably non-redundant but at substantially lower accuracy.}}
    \label{fig:teaser_spaces}
\end{figure}

To verify that the diversity comparison in the main text is not an artifact of the chosen feature space, we recompute APS and CC for all methods \hlsixt{in two alternative spaces: a model-agnostic semantic space, and a raw \emph{unwhitened} gradient space that complements the whitened gradient space used in the main text.}
The first space embeds each instruction--response pair with a fixed off-the-shelf sentence encoder (all-MiniLM-L6-v2; Sentence-BERT~\citep{reimers2019sentencebert}) and is independent of any method's selection geometry; this kind of common-embedding criterion is standard in data selection and coreset construction~\citep{sener2018coreset,lin2011submodular,abbas2023semdedup,yu2024diversify} and was used by a recent systematic study of selection strategies~\citep{yang2025diversity}.
For this space (denoted Neutral text) we report CC at $M=500$ clusters; \hlsixt{for the unwhitened gradient space (denoted Grad (no whit.)), CC is at $M=50$.}
Table~\ref{tab:diversity_spaces} reports APS$\downarrow$ / CC$\uparrow$ on Llama-3-8B (averaged over BBH/MMLU/TyDiQA) for all six selection strategies. \hlsixt{In both spaces, SROT dominates the influence-based baseline LESS in lower redundancy and higher coverage, and attains broader coverage than the OT-based TAROT; TAROT reaches a marginally lower APS than SROT in the unwhitened gradient space, but at substantially lower downstream accuracy. Purely coverage-oriented baselines (Random, SS, K-means) can match or exceed SROT on raw diversity, yet also at much lower accuracy (Fig.~\ref{fig:teaser_spaces}).}

\begin{table}[t]
    \centering
    \small
    \setlength{\tabcolsep}{8pt}
    \begin{tabular}{@{}l c c@{}}
        \toprule
        Method & Neutral (APS / CC) & \hlsixt{Grad no whit.\ (APS / CC)} \\
        \midrule
        Random  & 0.0993 / 0.981 & \hlsix{0.0362 / 0.607} \\
        SS      & 0.1128 / 0.973 & \hlsix{\textbf{0.0239} / 0.633} \\
        K-means & 0.0953 / 0.980 & \hlsix{0.0455 / \textbf{0.647}} \\
        LESS    & 0.1395 / 0.922 & \hlsix{0.0714 / 0.533} \\
        TAROT   & 0.1464 / 0.920 & \hlsix{0.0293 / 0.567} \\
        \textbf{SROT} & \textbf{0.0915} / \textbf{0.982} & \hlsix{0.0305 / 0.600} \\
        \bottomrule
    \end{tabular}
    \caption{\hlsixt{Diversity across two feature spaces on Llama-3-8B, averaged over BBH/MMLU/TyDiQA: a neutral sentence-embedding space and the unwhitened gradient space (the whitened gradient space is shown in the main-text teaser). Each entry is APS$\downarrow$ / CC$\uparrow$ (lower APS = less redundant; higher CC = broader coverage); \textbf{bold} marks the best value per metric within each space. SROT dominates LESS in both spaces and remains among the least redundant and broadest-covering methods; purely diversity-oriented baselines reach similar raw diversity only at much lower accuracy (Fig.~\ref{fig:teaser_spaces}).}}
    \label{tab:diversity_spaces}
\end{table}

\subsection{Sensitivity Analysis}
\label{app:additional_sensitivity}

\paragraph{Warm-up ratio.}
Table~\ref{tab:warmup_sensitivity} evaluates the sensitivity of SROT to the warm-up selection ratio on Llama-3-8B, with all other configurations fixed as in the main-results table in the main paper.
The results indicate that a 5\% warm-up subset is sufficient in our setting.

\begin{table}[htbp]
    \centering
    \begin{tabular}{l c c c c}
        \toprule
        Warm-up ratio & BBH & MMLU & TyDiQA F1 & TyDiQA EM \\
        \midrule
        5\%  & \hlnew{\textbf{0.6667}} & \hlnew{\textbf{0.6543}} & \hlnew{\textbf{71.31}} & \hlnew{\textbf{54.65}} \\
        10\%  & \hlnew{0.5926} & \hlnew{0.6514} & \hlnew{69.90} & \hlnew{51.80} \\
        20\%  & \hlnew{0.6049} & \hlnew{0.6529} & \hlnew{69.39} & \hlnew{52.00} \\
        \bottomrule
    \end{tabular}
    \caption{Sensitivity to the warm-up ratio on Llama-3-8B.}
    \label{tab:warmup_sensitivity}
\end{table}

\paragraph{Effect of the concentration parameter $c$.}
Table~\ref{tab:c_sensitivity_perf} reports downstream performance on Qwen2.5-7B under different capacity parameters.
Once $c$ reaches the target sparsity scale, performance remains reasonably robust near the default, with some task-dependent variation at larger values.

\begin{table}[htbp]
    \centering
    \begin{tabular}{l c c c c c}
        \toprule
        Task & $c=5$ & $c=10$ & $c=20$ & $c=50$ & $c=100$ \\
        \midrule
        BBH       & \hlnew{0.6667} & \hlnew{0.6296} & \hlnew{\textbf{0.6790}} & \hlnew{0.6420} & \hlnew{0.6420} \\
        MMLU      & \hlnew{0.7423} & \hlnew{0.7417} & \hlnew{\textbf{0.7428}} & \hlnew{0.7423} & \hlnew{0.7417} \\
        TyDiQA F1 & \hlnew{71.52} & \hlnew{71.29} & \hlnew{\textbf{72.31}} & \hlnew{70.86} & \hlnew{71.30} \\
        \bottomrule
    \end{tabular}
    \caption{Sensitivity to the concentration parameter $c$ on Qwen2.5-7B with a 5\% selection ratio.}
    \label{tab:c_sensitivity_perf}
\end{table}

\subsection{Simple Selection Baselines on Shared Features}
\label{app:simple_baselines}

\begin{hlblock}
Table~\ref{tab:same_feature_baselines} compares SROT with two traditional selection rules operating on the same processed (whitened and normalized) gradient features. Similarity Selection (SS) first represents the target set by averaging its processed target features, then ranks source examples by cosine similarity to this target prototype and selects the Top-$k$ examples. K-means runs clustering on the processed source features with the number of clusters equal to the selection budget, and then selects the source example closest to each cluster center; unlike SS and SROT, this baseline does not use the target features. Since all three methods share the identical feature space, this comparison isolates the effect of the selection objective from that of the feature geometry: SROT outperforms both alternatives, indicating that the gain of SROT comes from the coupled transport objective rather than from the whitening-based feature processing alone.
\end{hlblock}

\begin{table}[htbp]
    \centering
    \begin{tabular}{l c c c c}
        \toprule
        Method & BBH & MMLU & TyDiQA F1 & TyDiQA EM \\
        \midrule
        SS      & \hlnew{0.6543} & 0.6512 & 70.30 & \hlnew{54.35} \\
        K-means & 0.6049 & 0.6533 & 68.14 & 50.87 \\
        \textbf{SROT} & \hlnew{\textbf{0.6667}} & \hlnew{\textbf{0.6543}} & \hlnew{\textbf{71.31}} & \hlnew{\textbf{54.65}} \\
        \bottomrule
    \end{tabular}
    \caption{\hlnewtext{Simple selection baselines on Llama-3-8B with a 5\% selection ratio, on the same processed gradient features.}}
    \label{tab:same_feature_baselines}
\end{table}

\subsection[Effect of the Concentration Parameter c]{Effect of the Concentration Parameter $c$}
\label{app:c_sensitivity}
\begin{figure}[ht]
    \centering
    \begin{subfigure}[t]{0.24\textwidth}
        \centering
        \includegraphics[width=\linewidth]{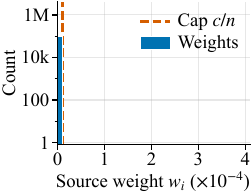}
        \caption{$c=1$}
        \label{fig:hist_c1}
    \end{subfigure}\hfill
    \begin{subfigure}[t]{0.24\textwidth}
        \centering
        \includegraphics[width=\linewidth]{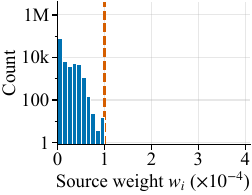}
        \caption{$c=10$}
        \label{fig:hist_c5}
    \end{subfigure}\hfill
    \begin{subfigure}[t]{0.24\textwidth}
        \centering
        \includegraphics[width=\linewidth]{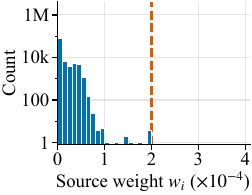}
        \caption{$c=20$}
        \label{fig:hist_c10}
    \end{subfigure}\hfill
    \begin{subfigure}[t]{0.24\textwidth}
        \centering
        \includegraphics[width=\linewidth]{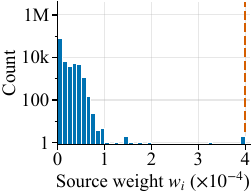}
        \caption{$c=40$}
        \label{fig:hist_c20}
    \end{subfigure}

    \caption{Effect of the capacity parameter $c$ on the distribution of \textcolor{black}{source weights $w_i$} on the MMLU target dataset.
    \textcolor{black}{The dashed line indicates the capacity threshold $c/n$ under uniform priors.}}
    \label{fig:c_hist_group}
\end{figure}

We visualize the empirical distribution of the learned source weights $\{w_i\}_{i=1}^n$ on the MMLU dataset under different capacity parameters $c\in\{1,10,20,40\}$, as shown in Figure~\ref{fig:c_hist_group}.
Under uniform priors $\mu=\frac{1}{n}\mathbf{1}_n$ and $\nu=\frac{1}{m}\mathbf{1}_m$, the capacity constraint reduces to $0\le w_i \le c/n$.
\textcolor{black}{Each histogram plots the source weights $w_i$, and the dashed vertical line marks the corresponding cap $c/n$.}

When $c=1$, the constraint becomes $\mathbf{w}\le \mu$ together with $\mathbf{1}_n^\top\mathbf{w}=1$, which forces $\mathbf{w}=\mu$.
Therefore, SROT degenerates to the classical balanced OT setting, and all source weights remain uniform at $1/n$.

As $c$ increases, the constraint is progressively relaxed, allowing individual source points to take larger weights.
Consequently, the weight distribution develops a heavier right tail, and the mass concentrates on fewer source points, yielding a sparser effective support.
Notably, the distribution shift becomes marginal as $c$ increases from $20$ to $40$, indicating saturation. This supports our default setting of $c=20$.

{\color{black}
\subsection{Selected-Subset Matching Quality}
\label{app:subset_matching}
We compare the Wasserstein costs between the selected subsets and the target distributions on Llama-3-8B. As shown in Table~\ref{tab:subset_wasserstein}, SROT achieves the lowest cost on all three benchmarks, indicating closer distribution matching.
\par}

\begin{table}[htbp]
    \centering
    \color{black}
    \captionsetup{labelfont={color=black}}
    \begin{tabular}{lccc}
        \toprule
        Method & BBH $W_2^2$ $\downarrow$ & MMLU $W_2^2$ $\downarrow$ & TyDiQA $W_2^2$ $\downarrow$ \\
        \midrule
        SROT & \textbf{1.9271} & \textbf{1.9196} & \textbf{1.9385} \\
        TAROT & 1.9474 & 1.9372 & 1.9634 \\
        LESS & 1.9471 & 1.9348 & 1.9639 \\
        Random & 1.9506 & 1.9421 & 1.9688 \\
        \bottomrule
    \end{tabular}
    \caption{\textcolor{black}{Wasserstein costs between selected subsets and target distributions on Llama-3-8B. Lower values indicate closer distribution matching.}}
    \label{tab:subset_wasserstein}
\end{table}

\begin{table}[htbp]
    \centering
    \begingroup
    \color{black}
    \begin{tabular}{lcc}
        \toprule
        Method & Llama-3-8B BBH (\%) & Qwen2.5-7B BBH (\%) \\
        \midrule
        Random & 63.95 & 65.37 \\
        LESS & 64.66 & 66.51 \\
        TAROT & 64.97 & 66.08 \\
        \textbf{SROT} & \textbf{65.71} & \textbf{66.57} \\
        \bottomrule
    \end{tabular}
    \caption{\textcolor{black}{BBH results on 1,080 test examples with 69 validation examples at the 5\% selection ratio.}}
    \label{tab:bbh_full_test}
    \endgroup
\end{table}

\bibliography{reference}